\pdfoutput=1
\documentclass[10pt,twocolumn]{article}
\usepackage[T1]{fontenc}
\usepackage[utf8]{inputenc}
\usepackage[letterpaper,textwidth=7in,textheight=9.1in,columnsep=0.3in,centering]{geometry}
\usepackage{newtxtext}
\usepackage{amsmath}
\usepackage{newtxmath}
\usepackage{microtype}
\usepackage{graphicx}
\usepackage{booktabs}
\usepackage[font=small,labelfont=bf]{caption}
\usepackage[numbers,sort&compress]{natbib}
\usepackage{authblk}
\usepackage[compact]{titlesec}
\usepackage[table]{xcolor}
\definecolor{gain}{HTML}{D3EDCB}
\definecolor{loss}{HTML}{FBDCC4}
\definecolor{gold}{HTML}{FFE48F}
\definecolor{silver}{HTML}{D9DCE0}
\usepackage[colorlinks,allcolors=blue!50!black]{hyperref}
\hypersetup{
  pdftitle={EvRACE-6D: Multi-Object 6D Pose Estimation from Events with Continuous Synthetic Event Video and Canonical-Pixel Decoding},
  pdfauthor={Paul Julius K\"uhn, Pavel Rojtberg}}
\graphicspath{{figures/}}
\titlespacing*{\paragraph}{0pt}{0.8ex plus 0.3ex minus 0.1ex}{0.8em}
\renewcommand{\dbltopfraction}{0.9}

\newcommand{\add}{\mbox{ADD(-S)}}
\newcommand{\cp}{CP}
\newcommand{\dsname}{YCB-Ev Motion}
\newcommand*{\projecturl}{https://juliusvrar.github.io/evrace6d/}
\DeclareRobustCommand{\swatch}[2]{{\setlength{\fboxsep}{1.2pt}\colorbox{#1}{#2}}}

\title{\vspace{-1.5em}\textbf{EvRACE-6D: Multi-Object 6D Pose Estimation from Events with Continuous Synthetic Event Video and Canonical-Pixel Decoding}}
\author{Paul Julius K\"uhn}
\author{Pavel Rojtberg}
\affil{Fraunhofer IGD\\ \texttt{\{julius.kuehn, pavel.rojtberg\}@igd.fraunhofer.de}}
\date{}

\begin{document}
\maketitle
\begin{abstract}
Event cameras suit object pose estimation under fast motion and difficult light, but real event recordings with 6D pose labels are scarce. We present EvRACE-6D, a network that predicts the class, box and 6D pose of all known objects in a 33\,ms event window in one pass. To our knowledge, it is the first set-prediction model for multi-object 6D pose estimation from events, that is, a DETR-style model without non-maximum suppression. Its weights are initialised from an RGB pose network, and all events seen in training are synthetic. We make two further contributions. First, we build \dsname{}, continuous synthetic event video with varied camera and object motion and 1\,kHz pose labels, and we study what it adds to the transfer to real recordings. Second, we introduce canonical-pixel decoding (\cp{}). At a fixed focal length an object keeps its size in pixels, but the pose decoder ties box extents to the size of the input canvas, which grows with the test sensor. \cp{} expresses extents in training pixels, has no parameters and needs no retraining. It raises \add{}$0.5d$ on all four physical benchmarks we tested, by 3.1 to 18.0 points, and on a simulated one. EvRACE-6D then reaches up to 71.3\,\% on real recordings. Against the same architecture trained on images reconstructed from the events, also with \cp{}, it is better on two physical benchmarks, on par on one and behind on E-POSE and the simulated benchmark, and it needs 22.8 instead of 35.4\,ms per window.
\ifx\projecturl\empty\else Project page with videos: \href{\projecturl}{\texttt{\projecturl}}.\fi
\end{abstract}

\section{Introduction}
\label{sec:intro}

\begin{figure*}[t]
\centering
\includegraphics[width=\textwidth]{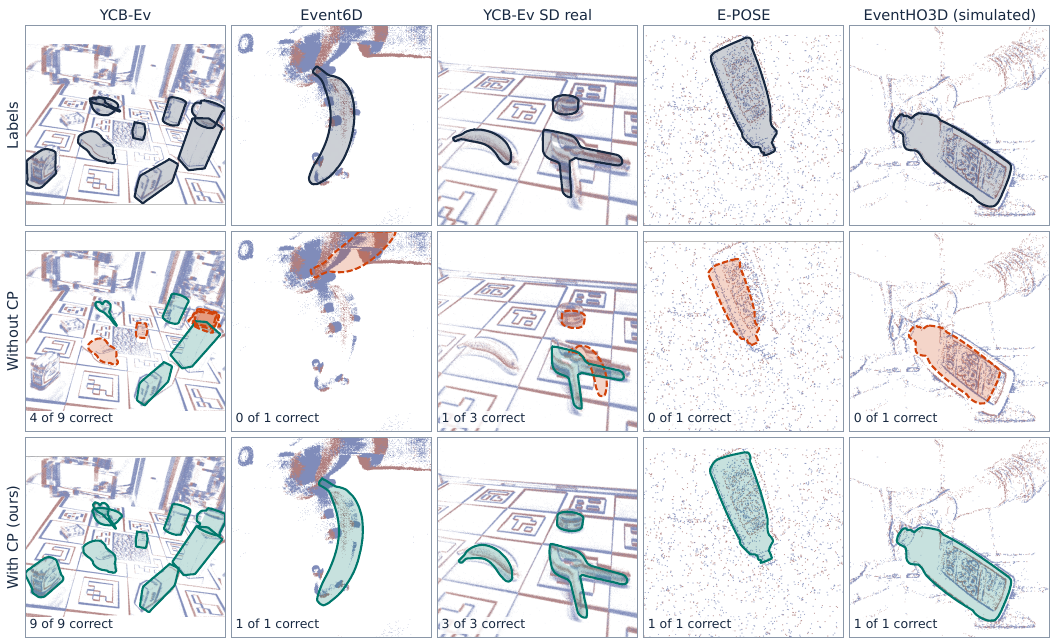}
\caption{EvRACE-6D on all five test datasets, trained without any real events. \textbf{Top}: labels. \textbf{Middle} and \textbf{bottom}: the same weights without and with \cp{}. Shapes are the object models at the predicted poses. Solid green: \add{} error below $0.5d$. Dashed orange: larger error. The windows are selected to show the effect of \cp{}. Appendix~\ref{app:examples}, Fig.~\ref{fig:fixed} shows windows we did not select. The events of EventHO3D~\cite{kang2026event6d} are simulated from HO-3D~\cite{hampali2020honnotate,hampali2021ho3dv3}. Recordings from \cite{rojtberg2025ycbev,kang2026event6d,rojtberg2025ycbevsd,abdulhay2025epose}.}
\label{fig:qualitative}
\end{figure*}

A robot that grasps an object, or a headset that augments it, needs the object's 3D rotation and translation relative to the camera. Frame cameras blur under fast motion and saturate in difficult light. Event cameras report brightness changes per pixel with microsecond resolution and high dynamic range~\cite{gallego2022survey}, which makes them attractive for this task. Learned event-based pose estimation is held back by data. Pose labels are expensive to record, sensors differ in resolution and noise, and real datasets with 6D labels are few.

Most work on object pose from events tracks an object from a known starting pose~\cite{kang2026event6d,li2026fusion,glover2024edopt,liu2024flowguided}. Learned estimation without a starting pose has been shown with one network per object on detector crops~\cite{abdulhay2026aee}, and with the one-stage network YOLO-6D-Pose, trained for 21 objects on synthetic events~\cite{rojtberg2025ycbevsd}. We work in the setting of the latter and extend it: one network, many objects, a single short event window, training on synthetic events only, and testing on four physical benchmarks with sensors the network has not seen.

This paper makes three contributions.
\begin{enumerate}
\setlength{\itemsep}{2pt}
\item \textbf{An event-based set-prediction model.} EvRACE-6D adapts RACE-6D~\cite{ha2026race6d}, a transformer that predicts object poses from RGB images, to event windows. To our knowledge, it is the first set-prediction model for multi-object 6D pose estimation from events: a fixed set of queries returns all objects in one pass, without non-maximum suppression, an external detector or an initial pose. We evaluate it zero-shot on four physical benchmarks and one simulated benchmark.
\item \textbf{\dsname{}: continuous synthetic event video, and a study of transfer.} We build a generator and use it to render this dataset. Each sequence lasts 4 to 6 seconds, draws on eight motion primitives, may contain independently moving objects, keeps the state of the simulated sensor throughout, and carries pose and velocity labels at 1\,kHz. Controlled runs separate the effect of motion from the effect of viewpoint coverage.
\item \textbf{Canonical-pixel decoding (\cp{}).} The decoder of RACE-6D predicts box extents as fractions of the input canvas and samples image features at positions scaled by these extents. At a fixed focal length, however, an object has the same size in pixels on every canvas. When a test sensor needs a larger canvas, the decoder therefore looks at the wrong places. \cp{} follows from this geometry: it expresses extents in pixels of the training canvas. It has no parameters, applies to trained weights and helps on every benchmark with a larger canvas.
\end{enumerate}

We report results with and without \cp{} for the same weights, so that its effect is visible everywhere.

We also compare with a strong alternative: reconstruct grey-level images from the events and run a frame-based network on them. We train this reconstruction route with the same architecture on the same synthetic data and give it the same decoder. With \cp{} on both sides, the direct event route is better on YCB-Ev and Event6D, the two are on par on the real YCB-Ev SD recordings, and the reconstruction route is better on E-POSE and on the simulated EventHO3D (Sec.~\ref{sec:routes}). \cp{} improves both routes, and the direct route needs only about two thirds of the time per window.

\section{Related work}
\label{sec:related}

\begin{table*}[t]
\centering
\scriptsize
\setlength{\tabcolsep}{3.6pt}
\caption{Event datasets with 6D object pose labels. Values as stated in the cited papers, a dash means not stated. Counts are given in the unit of each paper, so sizes are not directly comparable. \textbf{Bold}: our dataset.}
\label{tab:datasets}
\begin{tabular}{@{}llrlllll@{}}
\toprule
Dataset & Published & Objects & Size & Event resolution & Labels (Hz) & Motion & Velocity \\
\midrule
\multicolumn{8}{@{}l}{\textit{Real events}} \\
YCB-Ev~\cite{rojtberg2025ycbev} & ECCVW 2024 & 21 & 21 sequences, 7:43\,min & $1280\times720$ & 30 & moving camera & -- \\
E-POSE~\cite{abdulhay2025epose} & Sci.\ Data 2025 & 13 & 306 sequences, over 1\,h & $346\times260$ & 100 & camera on a robot arm & -- \\
MTevent~\cite{mtevent} & CVPRW 2025 & 16 & 75 sequences of about 16\,s & $640\times480$ & 25 or 100 & moving camera, carried objects & -- \\
Event6D~\cite{kang2026event6d} & CVPR 2026 & 14 & 54\,556 samples & $1280\times720$ & 120 & hand-held objects & -- \\
Moving6DPoSe, real~\cite{bugueno2026moving} & arXiv 2026 & 16 & 550 sequences & $346\times260$, $1280\times720$ & -- & falling, thrown, swinging objects & -- \\
\midrule
\multicolumn{8}{@{}l}{\textit{Synthetic or simulated events}} \\
EventHO3D~\cite{kang2026event6d} & CVPR 2026 & 5 & 103\,462 samples & $640\times480$ & -- & hand-held, from real RGB video & -- \\
Moving6DPoSe, synthetic~\cite{bugueno2026moving} & arXiv 2026 & 16 & 1\,152 sequences & -- & 1000 & falling, thrown, approaching objects & -- \\
EventBlender6D~\cite{kang2026event6d} & CVPR 2026 & 1\,033 & 4\,132 sequences of 2\,s & $640\times480$ & 60 & orbiting camera, falling objects & -- \\
YCB-Ev SD~\cite{rojtberg2025ycbevsd} & ACCV 2026 & 21 & 50\,000 clips of 34\,ms & $640\times480$ & 1 per clip & linear camera motion & -- \\
\textbf{\dsname{} (ours)} & \textbf{\boldmath this work} & \textbf{\boldmath 21} & \textbf{\boldmath 600 sequences of 4 to 6\,s} & \textbf{\boldmath $640\times480$} & \textbf{\boldmath 1000} & \textbf{\boldmath 8 camera primitives, moving objects} & \textbf{\boldmath yes} \\
\bottomrule
\end{tabular}

\end{table*}

\begin{table*}[t]
\centering
\scriptsize
\setlength{\tabcolsep}{4.5pt}
\caption{Learned networks for object pose from events, trained on synthetic data. \textit{Italic} marks the setting we study: no initial pose, many objects in one network, no separate detector, set prediction and a test on real recordings. EventTrack6D tracks objects it has not seen in training, which our network cannot do. Table~\ref{tab:published} compares accuracy where objects and data allow it.}
\label{tab:methods}
\begin{tabular}{@{}llllllll@{}}
\toprule
Method & Published & Input & Initial pose & Objects / network & Extra detector & Set prediction & Real test data \\
\midrule
EventTrack6D~\cite{kang2026event6d} & CVPR 2026 & events, depth & yes & novel, from CAD model & -- & -- & \textit{yes} \\
AEE~\cite{abdulhay2026aee} & RA-L 2026 & events & \textit{no} & one & yes & no & \textit{yes} \\
YOLO-6D-Pose (events)~\cite{rojtberg2025ycbevsd} & ACCV 2026 & events & \textit{no} & \textit{21} & \textit{no} & no & \textit{yes} \\
E2VID + RACE-6D (our baseline) & this work & images from events & \textit{no} & \textit{21} & \textit{no} & \textit{yes} & \textit{yes} \\
\textbf{EvRACE-6D (ours)} & \textbf{this work} & \textbf{events} & \textbf{\textit{no}} & \textbf{\textit{21}} & \textbf{\textit{no}} & \textbf{\textit{yes}} & \textbf{\textit{yes}} \\
\bottomrule
\end{tabular}

\end{table*}

\paragraph{Object pose from events.} Most methods track. Geometric trackers align events with lines~\cite{liu2024line}, with corners through optical flow~\cite{liu2024flowguided}, or with a known object model~\cite{glover2024edopt,wang2026energy}. Others add a second sensor or a learned part: early work fuses events with RGB-D~\cite{dubeau2020rgbde}, a keypoint network feeds an event-based tracker~\cite{wang2026keypoint}, and event-based optical flow is combined with templates~\cite{li2026fusion} or with an RGB pose estimator~\cite{li2025flowframes}. EventTrack6D~\cite{kang2026event6d}, EventProp6D~\cite{han2026eventprop}, PoseStreamer~\cite{yang2025posestreamer} and TORVIC~\cite{roussel2026torvic} follow novel objects with events and depth or RGB. TORVIC also uses images reconstructed from events to update the pose between frames.

Fewer methods estimate the pose without an initial one (Table~\ref{tab:methods}). AEE~\cite{abdulhay2026aee} trains one autoencoder per object on synthetic edge templates, detects the object with a separate network and retrieves the rotation. Each further object thus needs a network of its own, whereas EvRACE-6D covers all 21 objects with one network and no separate detector. Work on spacecraft estimates the pose of a single known target~\cite{rathinam2024spades,rathinam2026akida,mcleod2026rvt,janga2026direct}. The closest setting to ours is the baseline of YCB-Ev SD~\cite{rojtberg2025ycbevsd}: the RGB method YOLO-6D-Pose~\cite{maji2024yolo6d}, which builds on YOLOX~\cite{ge2021yolox}, trained for 21 objects on synthetic events and tested on synthetic and real ones. That paper calls it YOLOX6D, and we write \emph{YOLO-6D-Pose (events)} to separate it from the RGB original. EvRACE-6D differs in its set prediction, its training on continuous video and its evaluation on four physical benchmarks.

\paragraph{Event data with pose labels.} YCB-Ev~\cite{rojtberg2025ycbev}, E-POSE~\cite{abdulhay2025epose}, MTevent~\cite{mtevent}, Event6D~\cite{kang2026event6d} and Moving6DPoSe~\cite{bugueno2026moving} provide real recordings (Table~\ref{tab:datasets}). Synthetic events come from simulators that work on rendered or recorded frames~\cite{rebecq2018esim,gehrig2020video,hu2021v2e,joubert2021iebcs}. YCB-Ev SD renders 50,000 clips of 34\,ms with linear camera motion~\cite{rojtberg2025ycbevsd}. The authors of Event6D publish a large synthetic training set, and Moving6DPoSe contains synthetic sequences of its own objects. With \dsname{} we concentrate on motion: long sequences under one uninterrupted sensor simulation, a library of camera and object motions, and velocity labels.

\paragraph{Pose estimation as set prediction.} DETR~\cite{carion2020detr} predicts objects as a set and removes non-maximum suppression. T6D-Direct~\cite{amini2021t6d}, YOLOPose~\cite{amini2023yolopose}, PoET~\cite{jantos2023poet}, RACE-6D~\cite{ha2026race6d} and TinyDETR-Pose~\cite{kuehn2026tinydetr} transfer the idea to 6D pose from RGB images. For events, EvRT-DETR~\cite{torbunov2025evrtdetr} adapts the real-time detector RT-DETR~\cite{zhao2024rtdetr} to 2D detection, and recurrent detectors carry state between windows~\cite{gehrig2023rvt,xiang2026memory}. We use RACE-6D as the starting point and test recurrent variants (Appendix~\ref{app:temporal}). To our knowledge, EvRACE-6D is the first set-prediction model for 6D object pose estimation from events.

\paragraph{Changing cameras and image sizes.} Metric3D~\cite{yin2023metric3d} maps images to a canonical camera to resolve the ambiguity between focal length and depth, MonoIA~\cite{zhang2026monoia} embeds the intrinsics, and \citet{lian2022geometric} study how monocular 3D detectors react to geometric shifts. We follow the first idea and resample events to one focal length. The remaining change is the size of the canvas. Deformable DETR~\cite{zhu2021deformable} handles padding in a batch with \emph{valid ratios}: it rescales reference points and boxes by the share of the canvas that holds image content. Valid ratios reduce the influence of padding. They leave the canvas dependence in place when a larger sensor image fills the canvas, which is the case we address.

\paragraph{Events through reconstructed images.} E2VID~\cite{rebecq2021e2vid} reconstructs intensity video from events, so that frame-based networks can be applied. We train such a route on the same data as our direct model and report it next to our main results.

\section{EvRACE-6D}
\label{sec:method}

\begin{figure*}[t]
\centering
\includegraphics[width=\textwidth]{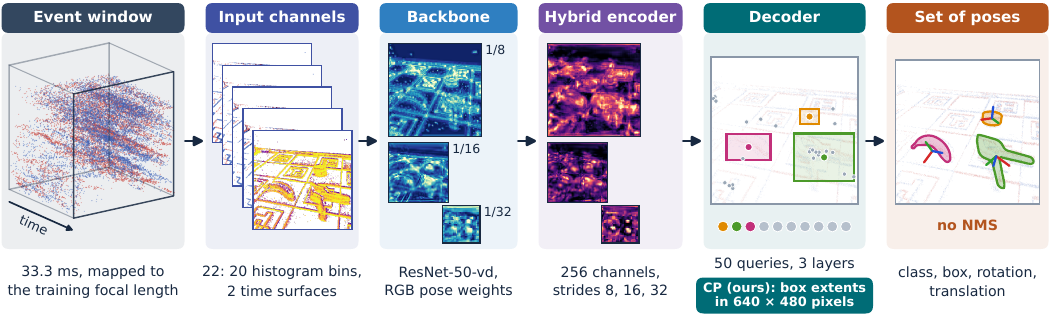}
\caption{EvRACE-6D. Events of one window are mapped to the focal length of the training camera and encoded as a 22-channel image. A convolutional backbone, a hybrid encoder and a query decoder with three layers return one class, box and pose per query. Canonical-pixel decoding (\cp{}) changes how the decoder interprets box extents at inference. Drawn from a real recording: four of the ten time bins with the time surface in front, the norm of the feature maps, and the boxes of the three labelled objects, with the box centres of all other queries as grey dots.}
\label{fig:architecture}
\end{figure*}

\subsection{Event input}
The input is one window of $\Delta t=33.3$\,ms that ends at the time $t$ for which poses are estimated. We undistort the events and map their coordinates to the focal length of the training camera ($f_x=1066.8$, $f_y=1067.5$ pixels). The relation between object size in pixels and depth is then the same for all sensors. Training windows have a canvas of $640\times480$ pixels. At test time the canvas grows to hold the whole mapped sensor image, with sides rounded up to multiples of 32. When the mapping enlarges the image, we jitter each event within the footprint of its source pixel.

We encode the window as an image with 22 channels. The first 20 are a histogram with two polarities and ten time bins, with counts clipped at ten and normalised logarithmically. The other two form a linear time surface, which stores the normalised time of the newest event per pixel and polarity.

\subsection{Network}
Figure~\ref{fig:architecture} shows the network. It keeps the architecture of RACE-6D~\cite{ha2026race6d} apart from the first layer. The backbone is a ResNet-50-vd~\cite{he2016resnet,he2019tricks} with outputs at strides 8, 16 and 32. The hybrid encoder of RT-DETR~\cite{zhao2024rtdetr} fuses them with 256 channels. The 50 encoder features with the highest class scores become the object queries. Three decoder layers with deformable attention~\cite{zhu2021deformable} refine each query. Each layer updates the 2D box, the rotation in the 6D representation of \citet{zhou2019rotation}, the depth, an offset between the box centre and the projected object origin, and 32 object keypoints. The depth is refined in the logarithm through a distribution over 33 bins. The image position of the origin and the depth give the 3D translation through the camera intrinsics. No non-maximum suppression is applied.

Training uses bipartite matching on class and box~\cite{carion2020detr}, a varifocal classification loss~\cite{zhang2021varifocal}, $\ell_1$ and generalised IoU losses for boxes, keypoint losses, and a pose loss on transformed model points. All decoder layers and the encoder proposals are supervised.

\subsection{Initialisation}
We start from the RACE-6D weights for the 21 YCB-V objects~\cite{xiang2018posecnn}, which were trained on real and synthetic RGB images. The first convolution is inflated from 3 to 22 channels. This follows two earlier works on events: EvRT-DETR~\cite{torbunov2025evrtdetr} shows that an RGB detection architecture works on events when only its input layer changes, and the baseline of YCB-Ev SD~\cite{rojtberg2025ycbevsd} starts from weights trained on RGB images. EvRACE-6D is thus trained on synthetic events only, but it inherits what the RGB network has learned about these objects. Our own study confirms the benefit: on synthetic validation data, stopped after 45 of 72 epochs at equal budget, starting from RACE-6D scored 70.0\,\%, starting from ImageNet 63.7\,\% and training from scratch 40.3\,\% in \add{}$0.5d$.

\subsection{Canonical-pixel decoding}
\label{sec:cp}

\begin{figure*}[t]
\centering
\includegraphics[width=\textwidth]{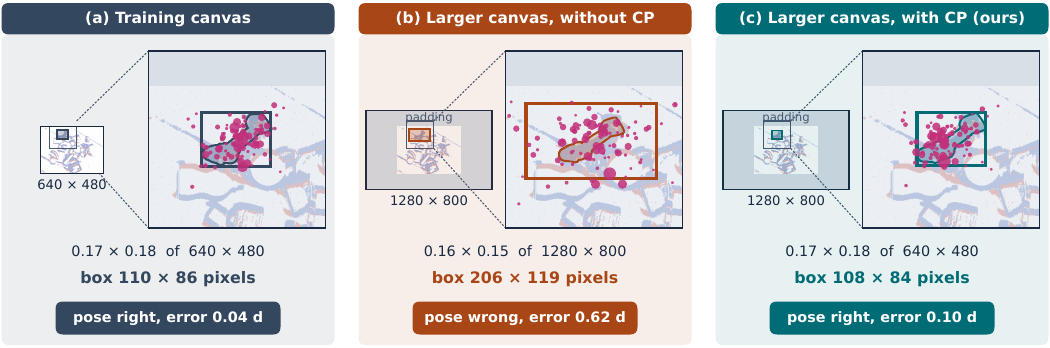}
\caption{Canonical-pixel decoding on real network outputs. The same events and the same weights on two canvases. The zoom shows one object with its predicted box, the outline of the predicted pose, and the sampling points of the last decoder layer (pink, larger for higher weight). \textbf{(a)}~On the training canvas, extents of $0.17\times0.18$ give a box of $110\times86$ pixels. \textbf{(b)}~On a larger canvas without \cp{}, similar extents mean more pixels: box and sampling points spread out, and the pose error exceeds half the object diameter $d$. \textbf{(c)}~With \cp{}, extents refer to the training canvas, and box and pose are right again. Selected example from the validation set of YCB-Ev SD.}
\label{fig:cp}
\end{figure*}

A query carries a reference box with centre $\mathbf{c}$ and extents $\mathbf{e}=(w,h)$, both as fractions of the canvas $(W,H)$. The attention of a decoder layer samples features at
\begin{equation}
\mathbf{p}_k=\mathbf{c}+\tfrac{1}{2n}\,\boldsymbol{\delta}_k\odot\mathbf{e},
\label{eq:legacy}
\end{equation}
where $\boldsymbol{\delta}_k$ is a learned offset and $n$ the number of points on the feature level. We call this the \emph{legacy decoder}, or \emph{without \cp{}}. At a fixed focal length, an object covers the same number of pixels on every canvas. In Eq.~\eqref{eq:legacy}, however, a given $\mathbf{e}$ covers more pixels on a larger canvas. The network has learned $\mathbf{e}$ and $\boldsymbol{\delta}_k$ on one canvas size, so on a larger canvas it samples too far from the centre and returns boxes that are too large (Fig.~\ref{fig:cp}b). The extents should therefore be measured in the unit that stays constant, the pixel of the training canvas.

\cp{} replaces the extents by
\begin{equation}
\tilde{\mathbf{e}}=\mathbf{s}\odot\mathbf{e},\qquad \mathbf{s}=\left(\tfrac{W_0}{W},\tfrac{H_0}{H}\right),
\label{eq:cp}
\end{equation}
with the training canvas $(W_0,H_0)=(640,480)$. We use $\tilde{\mathbf{e}}$ for sampling in every decoder layer and once for the returned box. The box enters the lateral translation, because the offset of the object origin is predicted relative to the box size. Centres, query embeddings and the refinement of the internal boxes stay as they are. \cp{} has no parameters, is applied at inference only, and is the identity at $640\times480$.

Valid ratios~\cite{zhu2021deformable} use the same kind of factor with the size of the image content in place of the training canvas. If a $640\times480$ image is padded, both factors are equal. If a larger sensor image fills the canvas, valid ratios are close to one and change little, while $\mathbf{s}$ still refers to the training size.

\section{Continuous synthetic event video}
\label{sec:generator}

\begin{figure*}[t]
\centering
\includegraphics[width=\textwidth]{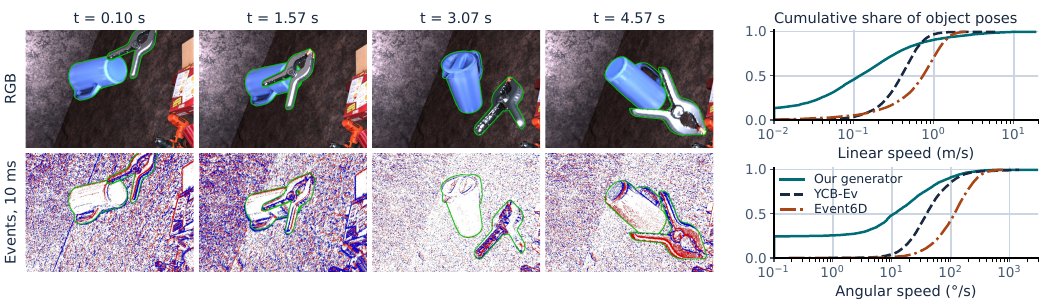}
\caption{\dsname{}. \textbf{Left}: four moments of one generated sequence, as RGB and as events of 10\,ms (red and blue by polarity). Contours mark the two objects that move independently. The other objects belong to the static pile. \textbf{Right}: distribution of object speed relative to the camera. The curve of our generator is sampled from its configuration (300 sampled sequences, 30\,Hz) and not measured on the rendered set. The curves of YCB-Ev and Event6D come from their pose labels.}
\label{fig:dataset}
\end{figure*}

YCB-Ev SD~\cite{rojtberg2025ycbevsd} covers many viewpoints with short clips, each with linear camera motion. Real recordings contain rotation, acceleration, pauses and moving objects, and a sensor whose state depends on what happened before the window. Our generator produces longer sequences with these properties (Fig.~\ref{fig:dataset}). We call the resulting dataset \dsname{}. The generator uses the 21 YCB-V objects~\cite{calli2015ycb,xiang2018posecnn} and BlenderProc~\cite{denninger2023blenderproc}.

\paragraph{Scenes and motion.} Objects with randomised material fall onto the floor of a textured room and form a pile. The camera follows a trajectory of 4 to 6 seconds made of two to six segments. Each segment draws one of eight primitives: constant or accelerated linear motion, orbit, pan and tilt, free spline, hand-held shake, jerk, and stop (examples in Appendix~\ref{app:motions}, Fig.~\ref{fig:motions}). Neighbouring segments are blended over 50 to 200\,ms, and position and rotation follow smooth splines. Constant linear speeds range from 0.02 to 3\,m/s, accelerated motion reaches up to 4\,m/s, and peak pan and tilt rates range from 5 to 600\,$^\circ$/s. These limits are set to cover the object speeds in YCB-Ev and Event6D. In 40\,\% of the sequences, one or two additional objects move independently near the pile.

\paragraph{Rendering.} We render linear-light images at a rate that follows the motion, so that the image moves by at most one pixel between frames, up to 10\,kHz. We render every frame and do not use learned frame interpolation. Pose and velocity labels come from the analytic trajectories at 1\,kHz. RGB images, depth maps and masks are stored at 30\,Hz.

\paragraph{Sensor.} We simulate events with IEBCS~\cite{joubert2021iebcs}. One simulated sensor runs through the whole sequence and is never reset, and we discard its first 50\,ms. Per sequence we randomise the contrast thresholds of both polarities (0.15 to 0.5), threshold noise, refractory period, latency, jitter, background activity and optical blur. Half of the sequences have a limited readout rate of 10 to 100 events per pixel and second. We chose this range after measuring the event rates of real recordings, among them three of our benchmarks. The focal length varies by $\pm10\,\%$ and the principal point by $\pm10$ pixels.

\paragraph{Size.} \dsname{} has 600 sequences with disjoint scenes: 525 for training, 25 for validation and 50 for testing. At 30\,Hz, the training part yields 77,592 labelled windows with 975,352 object instances.

\section{Experimental setup}
\label{sec:setup}

\begin{table*}[t]
\centering
\footnotesize
\setlength{\tabcolsep}{8pt}
\caption{Benchmarks. Windows are the evaluated windows, targets the labelled object instances that count. The canvas results from mapping the sensor to the training focal length, and $\mathbf{s}$ is the resulting \cp{} factor of Eq.~\eqref{eq:cp} for width and height (mean over sequences). E-POSE main is the subset of E-POSE release whose label timing we could settle. The windows of the YCB-Ev SD test set are single clips.}
\label{tab:benchmarks}
\begin{tabular}{@{}llrrrrlcc@{}}
\toprule
Benchmark & Events & Objects & Seq. & Windows & Targets & Sensor & Canvas & $\mathbf{s}$ \\
\midrule
YCB-Ev SD & synthetic & 21 & -- & 5\,000 & 92\,174 & $640\times480$ & $640\times480$ & 1.00, 1.00 \\
YCB-Ev & real & 21 & 21 & 13\,362 & 74\,003 & $1280\times720$ & $1632\times800$ & 0.39, 0.60 \\
Event6D & real & 6 & 6 & 1\,912 & 1\,912 & $1280\times720$ & $1152\times640$ & 0.56, 0.75 \\
EventHO3D & simulated & 4 & 13 & 20\,123 & 20\,123 & $640\times480$ & $1120\times832$ / 864 & 0.57, 0.57 \\
YCB-Ev SD real & real & 13 & 5 & 2\,928 & 8\,190 & $640\times480$ & $1248\times960$ & 0.51, 0.50 \\
E-POSE main & real & 5 & 43 & 16\,971 & 16\,971 & $346\times260$ & $1472\times1024$ & 0.43, 0.47 \\
E-POSE release & real & 5 & 90 & 32\,281 & 32\,281 & $346\times260$ & $1472\times1024$ & 0.43, 0.47 \\
\bottomrule
\end{tabular}

\end{table*}

\subsection{Benchmarks}
No real event recording is used for training or checkpoint selection. Three ranges of the generator were set with summary statistics of the benchmarks in view (Sec.~\ref{sec:generator}). Table~\ref{tab:benchmarks} lists the benchmarks.

\textbf{YCB-Ev}~\cite{rojtberg2025ycbev} contains cluttered table-top scenes recorded with a moving camera. We correct the time offset between the RGB labels and the events per sequence, measured from the recordings. \textbf{Event6D}~\cite{kang2026event6d} shows hand-held objects. We evaluate its real sequences whose objects also belong to YCB-V, at 30\,Hz. \textbf{YCB-Ev SD real} denotes the real test recordings distributed with YCB-Ev SD~\cite{rojtberg2025ycbevsd}. They are separate from its synthetic test set. \textbf{E-POSE}~\cite{abdulhay2025epose} was recorded with a low-resolution sensor. We use 90 of its recordings, which show one of five YCB-V objects at a time. The label timing of some recordings does not match the events. Our main protocol uses the 43 recordings whose timing we could settle: 23 were measured from the events, and 20 take the median correction of the same object and lighting, because their labels hardly depend on it. The secondary release protocol uses all 90 recordings with the released timing, and thus overlaps with the main one.

\textbf{EventHO3D} is the second evaluation set of the Event6D authors~\cite{kang2026event6d}. Its events are \emph{simulated} from 30\,Hz RGB video of hand-held objects, with poses from HO-3D~\cite{hampali2020honnotate,hampali2021ho3dv3}. We count it as a simulated benchmark. The synthetic test set of YCB-Ev SD serves as an in-domain reference. Its scenes contain unlabelled copies of some target objects, which lowers the scores measured on it (Appendix~\ref{app:copies}).

\subsection{Metrics}
\add{} is the mean distance between model points under the estimated and the true pose~\cite{hinterstoisser2012add}, with closest points for symmetric objects~\cite{xiang2018posecnn}. We report \add{}$0.5d$ and \add{}$0.1d$, the shares of targets with an error below $0.5d$ and $0.1d$, where $d$ is the object diameter. For each target we take the highest-scoring prediction of its class. A target without a prediction of its class counts as a failure.

For YCB-Ev SD, YCB-Ev and E-POSE we also report the average recall (AR) of the BOP benchmark~\cite{hodan2020bop,hodan2024bop} for its projected (MSPD) and 3D (MSSD) surface distances. E-POSE results are averages over sequences, since its sequences differ strongly in length. All other results pool the targets.

\subsection{Training}
\label{sec:training}
Training has two stages. Stage~1 runs for 72 epochs of 40,000 windows, half from YCB-Ev SD and half from \dsname{}. Its checkpoint is selected on the validation set of YCB-Ev SD. Stage~2 continues for 12 epochs. It mixes clips of four consecutive windows from \dsname{} with single windows. Half of the single windows come from YCB-Ev SD, the other half from 2,500 \emph{viewpoint windows}: 100 scenes of our generator, each seen from 25 independent viewpoints under linear motion. Its checkpoint is selected on the validation part of \dsname{}. The final network processes each window on its own and keeps no state.

We use AdamW~\cite{loshchilov2019adamw} with learning rate $10^{-4}$, reduced tenfold at epoch 60 of stage~1 and epoch 10 of stage~2, weight decay $10^{-4}$, an exponential moving average of the weights, and batches of 32 windows on four GPUs. Augmentation changes the time scale and the window length, rotates the camera by up to 30$^\circ$ in roll and 3$^\circ$ in tilt, drops events, flips polarities, erases regions, and adds background noise and hot pixels.

\subsection{Compared routes}
\label{sec:routesetup}
\textbf{Names.} RACE-6D is the RGB network we start from. EvRACE-6D is its architecture with an event input, trained on events. In our baseline E2VID + RACE-6D, the same architecture sees grey-level images that E2VID reconstructs from the events. \cp{} is a change of the decoder and works with both: \emph{with \cp{}} and \emph{without \cp{}} are the same weights with our decoder and with the original one.

The \textbf{direct route} is EvRACE-6D on events. The \textbf{reconstruction route} converts events to grey-level frames with the lightweight E2VID network~\cite{rebecq2021e2vid} and trains the RACE-6D architecture on these frames. It uses the same two stages, the same data and the original RGB input layer. Geometric augmentation is the same, and the photometric augmentation of RACE-6D replaces the event augmentation. On video, E2VID carries its recurrent state through the sequence, so this route sees more history than the single window of the direct route.

We train the direct route with three seeds and the reconstruction route with two chains of both stages. Tables give the mean and the sample standard deviation over these runs. Each run is evaluated without and with \cp{} on the same weights. For paired gains we also give 95\,\% intervals from 10,000 bootstrap draws over sequences. They describe the variation between recordings for the given runs and leave out training variance. We call one arm better only if all pairs of runs agree in sign and the mean difference is at least 2 points. Otherwise we call the arms on par. Coloured cells follow this rule unless a caption says otherwise.

\section{Results}
\label{sec:results}

\begin{table*}[t]
\centering
\footnotesize
\setlength{\tabcolsep}{2.2pt}
\caption{Main results in percent, mean $\pm$ sample standard deviation over three seeds (EvRACE-6D, events as input) or two training chains (our baseline E2VID + RACE-6D, reconstructed images as input). Both use the same architecture and training data, and each is evaluated without and with \cp{} on the same weights. \swatch{gold}{\textbf{Gold}}: better than each of the other three. \swatch{silver}{Silver}: \cp{} is better than the same network without \cp{}. Both follow the rule of Sec.~\ref{sec:routesetup}. $\uparrow$: higher is better. E-POSE numbers are averages over sequences. On the synthetic test the canvas has the training size, so \cp{} changes nothing. The baseline was not evaluated there.}
\label{tab:main}
\begin{tabular}{@{}lr@{\hspace{8pt}}rr@{\hspace{8pt}}rr@{\hspace{12pt}}rr@{\hspace{8pt}}rr@{}}
\toprule
 & & \multicolumn{4}{c}{\textbf{EvRACE-6D (ours)}: events in, 3 seeds} & \multicolumn{4}{c}{\textbf{E2VID + RACE-6D (baseline)}: images in, 2 chains} \\
\cmidrule(r{10pt}){3-6}\cmidrule{7-10}
 &  & \multicolumn{2}{c}{without CP} & \multicolumn{2}{c}{with CP (ours)} & \multicolumn{2}{c}{without CP} & \multicolumn{2}{c}{with CP (ours)} \\
\midrule
ADD(-S) (\%) & Targets & $0.5d$\,$\uparrow$ & $0.1d$\,$\uparrow$ & $0.5d$\,$\uparrow$ & $0.1d$\,$\uparrow$ & $0.5d$\,$\uparrow$ & $0.1d$\,$\uparrow$ & $0.5d$\,$\uparrow$ & $0.1d$\,$\uparrow$ \\
\midrule
YCB-Ev SD (synthetic) & 92\,174 & 69.00\,{\scriptsize$\pm$\,0.18} & 38.62\,{\scriptsize$\pm$\,0.11} & 69.00\,{\scriptsize$\pm$\,0.18} & 38.62\,{\scriptsize$\pm$\,0.11} & -- & -- & -- & -- \\
YCB-Ev & 74\,003 & 24.05\,{\scriptsize$\pm$\,1.93} & 1.66\,{\scriptsize$\pm$\,0.17} & \cellcolor{gold}\textbf{37.77}\,{\scriptsize$\pm$\,1.06} & \cellcolor{silver}6.11\,{\scriptsize$\pm$\,0.17} & 15.59\,{\scriptsize$\pm$\,2.56} & 1.12\,{\scriptsize$\pm$\,0.07} & \cellcolor{silver}26.08\,{\scriptsize$\pm$\,1.14} & \cellcolor{silver}4.17\,{\scriptsize$\pm$\,0.23} \\
Event6D & 1\,912 & 66.13\,{\scriptsize$\pm$\,0.71} & 6.62\,{\scriptsize$\pm$\,1.66} & \cellcolor{gold}\textbf{71.34}\,{\scriptsize$\pm$\,1.22} & \cellcolor{gold}\textbf{16.37}\,{\scriptsize$\pm$\,1.70} & 53.63\,{\scriptsize$\pm$\,0.48} & 4.24\,{\scriptsize$\pm$\,0.22} & \cellcolor{silver}61.61\,{\scriptsize$\pm$\,0.30} & \cellcolor{silver}12.11\,{\scriptsize$\pm$\,0.18} \\
EventHO3D (simulated) & 20\,123 & 20.90\,{\scriptsize$\pm$\,2.57} & 0.32\,{\scriptsize$\pm$\,0.07} & \cellcolor{silver}31.82\,{\scriptsize$\pm$\,1.89} & \cellcolor{silver}4.78\,{\scriptsize$\pm$\,0.33} & 30.50\,{\scriptsize$\pm$\,0.88} & 0.99\,{\scriptsize$\pm$\,0.29} & \cellcolor{gold}\textbf{48.46}\,{\scriptsize$\pm$\,0.30} & \cellcolor{gold}\textbf{8.16}\,{\scriptsize$\pm$\,1.14} \\
YCB-Ev SD real & 8\,190 & 42.28\,{\scriptsize$\pm$\,3.80} & 3.94\,{\scriptsize$\pm$\,0.91} & \cellcolor{silver}60.29\,{\scriptsize$\pm$\,1.56} & \cellcolor{silver}10.95\,{\scriptsize$\pm$\,0.85} & 35.43\,{\scriptsize$\pm$\,5.53} & 4.27\,{\scriptsize$\pm$\,0.94} & \cellcolor{silver}60.83\,{\scriptsize$\pm$\,0.66} & \cellcolor{silver}12.63\,{\scriptsize$\pm$\,0.56} \\
E-POSE main & 16\,971 & 44.57\,{\scriptsize$\pm$\,0.65} & 3.51\,{\scriptsize$\pm$\,0.28} & \cellcolor{silver}47.70\,{\scriptsize$\pm$\,1.74} & \cellcolor{silver}7.28\,{\scriptsize$\pm$\,2.55} & 40.23\,{\scriptsize$\pm$\,3.27} & 3.66\,{\scriptsize$\pm$\,1.70} & \cellcolor{gold}\textbf{61.79}\,{\scriptsize$\pm$\,0.06} & \cellcolor{gold}\textbf{13.45}\,{\scriptsize$\pm$\,1.88} \\
E-POSE release & 32\,281 & 29.12\,{\scriptsize$\pm$\,0.99} & 1.85\,{\scriptsize$\pm$\,0.17} & \cellcolor{silver}32.52\,{\scriptsize$\pm$\,0.91} & \cellcolor{silver}4.15\,{\scriptsize$\pm$\,1.60} & 24.96\,{\scriptsize$\pm$\,2.26} & 1.91\,{\scriptsize$\pm$\,0.82} & \cellcolor{gold}\textbf{43.23}\,{\scriptsize$\pm$\,0.45} & \cellcolor{gold}\textbf{6.88}\,{\scriptsize$\pm$\,1.26} \\
\midrule
Average recall (\%) & Targets & MSPD\,$\uparrow$ & MSSD\,$\uparrow$ & MSPD\,$\uparrow$ & MSSD\,$\uparrow$ & MSPD\,$\uparrow$ & MSSD\,$\uparrow$ & MSPD\,$\uparrow$ & MSSD\,$\uparrow$ \\
\midrule
YCB-Ev SD (synthetic) & 92\,174 & 53.14\,{\scriptsize$\pm$\,0.09} & 39.67\,{\scriptsize$\pm$\,0.04} & 53.14\,{\scriptsize$\pm$\,0.09} & 39.67\,{\scriptsize$\pm$\,0.04} & -- & -- & -- & -- \\
YCB-Ev & 74\,003 & 17.98\,{\scriptsize$\pm$\,1.21} & 4.88\,{\scriptsize$\pm$\,0.45} & \cellcolor{gold}\textbf{26.38}\,{\scriptsize$\pm$\,0.76} & \cellcolor{gold}\textbf{11.10}\,{\scriptsize$\pm$\,0.39} & 10.72\,{\scriptsize$\pm$\,1.51} & 2.91\,{\scriptsize$\pm$\,0.25} & \cellcolor{silver}17.90\,{\scriptsize$\pm$\,0.54} & \cellcolor{silver}6.85\,{\scriptsize$\pm$\,0.40} \\
E-POSE main & 16\,971 & 8.21\,{\scriptsize$\pm$\,1.00} & 10.64\,{\scriptsize$\pm$\,1.16} & \cellcolor{silver}15.47\,{\scriptsize$\pm$\,1.85} & \cellcolor{silver}13.21\,{\scriptsize$\pm$\,2.98} & 11.64\,{\scriptsize$\pm$\,2.64} & 8.38\,{\scriptsize$\pm$\,2.75} & \cellcolor{gold}\textbf{20.19}\,{\scriptsize$\pm$\,2.41} & \cellcolor{silver}17.23\,{\scriptsize$\pm$\,3.00} \\
E-POSE release & 32\,281 & 5.73\,{\scriptsize$\pm$\,1.02} & 7.01\,{\scriptsize$\pm$\,0.92} & \cellcolor{silver}10.90\,{\scriptsize$\pm$\,0.94} & 8.88\,{\scriptsize$\pm$\,1.69} & 8.20\,{\scriptsize$\pm$\,1.50} & 5.49\,{\scriptsize$\pm$\,1.36} & \cellcolor{gold}\textbf{13.69}\,{\scriptsize$\pm$\,1.75} & \cellcolor{silver}10.88\,{\scriptsize$\pm$\,2.31} \\
\bottomrule
\end{tabular}

\end{table*}

\begin{table*}[t]
\centering
\footnotesize
\setlength{\tabcolsep}{2.0pt}
\caption{\textbf{\cp{} helps both networks find more objects and locate them more precisely.} Each pair of columns shows the same weights without and with \cp{}, as mean $\pm$ sample standard deviation over runs. \textbf{Bold}: better with \cp{}, that is, recall by the rule of Sec.~\ref{sec:routesetup} or an error that is lower in every run. Without bold there is no clear change, and no value gets worse by these rules. Recall is the share of objects found, that is, with any prediction of their class, without a requirement on box overlap. The errors are medians over the objects found both without and with \cp{}, so that the same objects are compared. The second column gives their share. Depth is the part of the position error along the optical axis. For E-POSE, errors are medians within a sequence, averaged over sequences. For E-POSE release, 85 of 90 sequences have such targets in every direct run, and 90 and 87 in the two reconstruction chains. $\uparrow$: higher is better, $\downarrow$: lower is better.}
\label{tab:errors}
\begin{tabular}{@{}lr@{\hspace{16pt}}r@{\hspace{7pt}}r@{\hspace{16pt}}r@{\hspace{7pt}}r@{\hspace{16pt}}r@{\hspace{7pt}}r@{\hspace{16pt}}r@{\hspace{7pt}}r@{}}
\toprule
 & Found by & \multicolumn{2}{c@{\hspace{16pt}}}{Recall (\%)\,$\uparrow$} & \multicolumn{2}{c@{\hspace{16pt}}}{Rotation error ($^\circ$)\,$\downarrow$} & \multicolumn{2}{c@{\hspace{16pt}}}{Position error (mm)\,$\downarrow$} & \multicolumn{2}{c}{Depth error (mm)\,$\downarrow$} \\
\cmidrule(l{2pt}r{14pt}){3-4}\cmidrule(l{2pt}r{14pt}){5-6}\cmidrule(l{2pt}r{14pt}){7-8}\cmidrule(l{2pt}){9-10}
Benchmark & both (\%) & without & with \cp{} & without & with \cp{} & without & with \cp{} & without & with \cp{} \\
\midrule
\multicolumn{10}{@{}l}{\textbf{EvRACE-6D (ours)}, events in, three seeds} \\
YCB-Ev & 81.6 & 83.8\,{\scriptsize$\pm$\,1.3} & \textbf{92.7}\,{\scriptsize$\pm$\,0.9} & 78.0\,{\scriptsize$\pm$\,3.2} & \textbf{63.2}\,{\scriptsize$\pm$\,3.9} & 181.2\,{\scriptsize$\pm$\,21.8} & \textbf{111.3}\,{\scriptsize$\pm$\,8.3} & 115.9\,{\scriptsize$\pm$\,9.8} & \textbf{77.8}\,{\scriptsize$\pm$\,5.0} \\
Event6D & 97.6 & 98.2\,{\scriptsize$\pm$\,1.6} & 98.4\,{\scriptsize$\pm$\,1.1} & 16.3\,{\scriptsize$\pm$\,1.3} & \textbf{15.8}\,{\scriptsize$\pm$\,1.1} & 70.4\,{\scriptsize$\pm$\,3.2} & \textbf{50.9}\,{\scriptsize$\pm$\,3.3} & 63.7\,{\scriptsize$\pm$\,2.6} & \textbf{48.1}\,{\scriptsize$\pm$\,3.2} \\
EventHO3D (simulated) & 92.9 & 94.7\,{\scriptsize$\pm$\,1.1} & \textbf{96.9}\,{\scriptsize$\pm$\,1.2} & 112.0\,{\scriptsize$\pm$\,4.5} & \textbf{110.7}\,{\scriptsize$\pm$\,2.9} & 185.7\,{\scriptsize$\pm$\,12.5} & \textbf{129.4}\,{\scriptsize$\pm$\,7.7} & 157.3\,{\scriptsize$\pm$\,11.7} & \textbf{97.1}\,{\scriptsize$\pm$\,3.8} \\
YCB-Ev SD real & 79.7 & 81.7\,{\scriptsize$\pm$\,1.9} & \textbf{94.0}\,{\scriptsize$\pm$\,0.8} & 30.2\,{\scriptsize$\pm$\,1.3} & \textbf{27.3}\,{\scriptsize$\pm$\,1.5} & 93.1\,{\scriptsize$\pm$\,17.0} & \textbf{48.8}\,{\scriptsize$\pm$\,0.9} & 74.9\,{\scriptsize$\pm$\,15.4} & \textbf{40.3}\,{\scriptsize$\pm$\,1.3} \\
E-POSE main & 79.8 & 85.1\,{\scriptsize$\pm$\,1.8} & \textbf{88.4}\,{\scriptsize$\pm$\,1.0} & 54.1\,{\scriptsize$\pm$\,3.1} & 54.2\,{\scriptsize$\pm$\,2.9} & 202.6\,{\scriptsize$\pm$\,12.3} & 193.0\,{\scriptsize$\pm$\,3.7} & 150.9\,{\scriptsize$\pm$\,5.3} & 145.2\,{\scriptsize$\pm$\,5.2} \\
E-POSE release & 59.3 & 64.7\,{\scriptsize$\pm$\,1.6} & \textbf{70.0}\,{\scriptsize$\pm$\,1.6} & 72.0\,{\scriptsize$\pm$\,3.5} & 72.4\,{\scriptsize$\pm$\,1.7} & 270.4\,{\scriptsize$\pm$\,11.6} & \textbf{267.2}\,{\scriptsize$\pm$\,15.3} & 210.5\,{\scriptsize$\pm$\,7.0} & \textbf{202.1}\,{\scriptsize$\pm$\,4.6} \\
\midrule
\multicolumn{10}{@{}l}{\textbf{E2VID + RACE-6D (baseline)}, images in, two chains} \\
YCB-Ev & 68.3 & 71.2\,{\scriptsize$\pm$\,4.3} & \textbf{86.7}\,{\scriptsize$\pm$\,1.1} & 90.8\,{\scriptsize$\pm$\,1.6} & \textbf{82.1}\,{\scriptsize$\pm$\,0.8} & 295.3\,{\scriptsize$\pm$\,76.0} & \textbf{193.8}\,{\scriptsize$\pm$\,21.2} & 168.0\,{\scriptsize$\pm$\,38.1} & \textbf{117.8}\,{\scriptsize$\pm$\,11.5} \\
Event6D & 90.7 & 91.7\,{\scriptsize$\pm$\,2.0} & 93.5\,{\scriptsize$\pm$\,1.6} & 22.4\,{\scriptsize$\pm$\,0.6} & \textbf{21.2}\,{\scriptsize$\pm$\,0.0} & 89.0\,{\scriptsize$\pm$\,4.3} & \textbf{54.4}\,{\scriptsize$\pm$\,0.7} & 79.4\,{\scriptsize$\pm$\,3.7} & \textbf{49.2}\,{\scriptsize$\pm$\,0.3} \\
EventHO3D (simulated) & 92.0 & 93.2\,{\scriptsize$\pm$\,4.3} & \textbf{96.5}\,{\scriptsize$\pm$\,1.9} & 68.5\,{\scriptsize$\pm$\,4.3} & \textbf{59.4}\,{\scriptsize$\pm$\,6.1} & 119.6\,{\scriptsize$\pm$\,8.9} & \textbf{61.6}\,{\scriptsize$\pm$\,0.6} & 102.6\,{\scriptsize$\pm$\,12.7} & \textbf{51.0}\,{\scriptsize$\pm$\,0.0} \\
YCB-Ev SD real & 68.5 & 69.8\,{\scriptsize$\pm$\,7.9} & \textbf{92.4}\,{\scriptsize$\pm$\,1.4} & 33.3\,{\scriptsize$\pm$\,1.9} & \textbf{26.9}\,{\scriptsize$\pm$\,0.2} & 89.0\,{\scriptsize$\pm$\,2.1} & \textbf{45.4}\,{\scriptsize$\pm$\,2.5} & 67.4\,{\scriptsize$\pm$\,1.4} & \textbf{37.3}\,{\scriptsize$\pm$\,2.3} \\
E-POSE main & 87.7 & 90.7\,{\scriptsize$\pm$\,0.1} & \textbf{94.7}\,{\scriptsize$\pm$\,0.2} & 52.6\,{\scriptsize$\pm$\,7.8} & \textbf{48.9}\,{\scriptsize$\pm$\,6.5} & 198.2\,{\scriptsize$\pm$\,27.5} & \textbf{116.3}\,{\scriptsize$\pm$\,0.3} & 152.7\,{\scriptsize$\pm$\,25.2} & \textbf{86.2}\,{\scriptsize$\pm$\,8.8} \\
E-POSE release & 67.3 & 69.6\,{\scriptsize$\pm$\,2.1} & \textbf{78.4}\,{\scriptsize$\pm$\,1.8} & 79.0\,{\scriptsize$\pm$\,1.7} & \textbf{74.3}\,{\scriptsize$\pm$\,0.0} & 261.6\,{\scriptsize$\pm$\,27.3} & \textbf{165.8}\,{\scriptsize$\pm$\,11.1} & 209.7\,{\scriptsize$\pm$\,12.9} & \textbf{131.6}\,{\scriptsize$\pm$\,7.0} \\
\bottomrule
\end{tabular}

\end{table*}

\begin{table*}[t]
\centering
\scriptsize
\setlength{\tabcolsep}{1.9pt}
\caption{Our networks next to published numbers, in percent. YCB-Ev SD: \add{}$0.5d$ on its synthetic test set and its real recordings, all rows scored as in the YCB-Ev SD paper (five symmetric objects, real recordings averaged over objects), so our values are lower than in Table~\ref{tab:main}. E-POSE: released labels and the 12 recording conditions of AEE, average over sequences. Rot.\ is the error with the true translation, Full the error of the full pose. AEE counts detected targets, and we list all targets as well. Our rows show mean $\pm$ sample standard deviation over seeds or chains. The network trained on YCB-Ev SD only runs without \cp{}. $^1$~One run. \swatch{gold}{\textbf{Gold}}: highest mean of a column, with the number in bold if it is ours. \swatch{silver}{Silver}: second highest. On E-POSE, colours compare the rows for detected targets.}
\label{tab:published}
\begin{tabular}{@{}lllr@{\hspace{4pt}}r@{\hspace{6pt}}rr@{\hspace{4pt}}rr@{\hspace{4pt}}rr@{\hspace{4pt}}rr@{}}
\toprule
 & & & \multicolumn{2}{c}{YCB-Ev SD} & \multicolumn{8}{c}{E-POSE release, ADD-S at $0.1d$ for every object\,$\uparrow$} \\
\cmidrule(r){4-5}\cmidrule{6-13}
 & & Targets & synth. & real & \multicolumn{2}{c}{Bleach cleanser} & \multicolumn{2}{c}{Wood block} & \multicolumn{2}{c}{Mustard bottle} & \multicolumn{2}{c}{Scissors} \\
Method & Published & counted & $0.5d$\,$\uparrow$ & $0.5d$\,$\uparrow$ & Rot. & Full & Rot. & Full & Rot. & Full & Rot. & Full \\
\midrule
YOLO-6D-Pose (events)~\cite{rojtberg2025ycbevsd}, size s & ACCV 2026 & all & 29.8 & 15.2 & -- & -- & -- & -- & -- & -- & -- & -- \\
YOLO-6D-Pose (events)~\cite{rojtberg2025ycbevsd}, size m & ACCV 2026 & all & 37.9 & -- & -- & -- & -- & -- & -- & -- & -- & -- \\
AEE~\cite{abdulhay2026aee}, 1 network per object & RA-L 2026 & detected & -- & -- & \cellcolor{gold}99.6 & \cellcolor{gold}83.6 & \cellcolor{gold}74.6 & 2.5 & \cellcolor{gold}77.6 & \cellcolor{gold}25.7 & \cellcolor{gold}96.1 & \cellcolor{gold}53.0 \\
\midrule
\multicolumn{13}{@{}l}{\textit{One network for 21 objects, ours}} \\
EvRACE-6D, trained on YCB-Ev SD only & ours & all & \cellcolor{gold}\textbf{69.0}\,{\scriptsize$\pm$\,0.2} & 0.0$^{1}$ & -- & -- & -- & -- & -- & -- & -- & -- \\
EvRACE-6D, without CP & ours & all & \cellcolor{silver}65.5\,{\scriptsize$\pm$\,0.1} & 38.8\,{\scriptsize$\pm$\,4.1} & 64.3\,{\scriptsize$\pm$\,2.5} & 18.2\,{\scriptsize$\pm$\,4.2} & 64.8\,{\scriptsize$\pm$\,1.9} & 5.6\,{\scriptsize$\pm$\,1.4} & 37.3\,{\scriptsize$\pm$\,2.4} & 7.0\,{\scriptsize$\pm$\,3.0} & 25.8\,{\scriptsize$\pm$\,1.0} & 6.3\,{\scriptsize$\pm$\,3.2} \\
 &  & detected &  &  & 65.2\,{\scriptsize$\pm$\,1.9} & \cellcolor{silver}18.4\,{\scriptsize$\pm$\,4.3} & 65.0\,{\scriptsize$\pm$\,1.8} & 5.6\,{\scriptsize$\pm$\,1.4} & 65.8\,{\scriptsize$\pm$\,6.4} & 9.4\,{\scriptsize$\pm$\,3.7} & \cellcolor{silver}69.8\,{\scriptsize$\pm$\,4.1} & 13.5\,{\scriptsize$\pm$\,8.1} \\
\textbf{EvRACE-6D, with CP} & ours & all & \cellcolor{silver}65.5\,{\scriptsize$\pm$\,0.1} & \cellcolor{gold}\textbf{54.2}\,{\scriptsize$\pm$\,0.6} & 63.1\,{\scriptsize$\pm$\,3.5} & 10.0\,{\scriptsize$\pm$\,1.9} & 62.5\,{\scriptsize$\pm$\,1.0} & 12.7\,{\scriptsize$\pm$\,4.8} & 42.9\,{\scriptsize$\pm$\,3.5} & 17.9\,{\scriptsize$\pm$\,2.1} & 28.8\,{\scriptsize$\pm$\,1.9} & 8.9\,{\scriptsize$\pm$\,4.4} \\
 &  & detected &  &  & \cellcolor{silver}66.3\,{\scriptsize$\pm$\,0.4} & 10.4\,{\scriptsize$\pm$\,1.9} & 63.0\,{\scriptsize$\pm$\,1.2} & \cellcolor{silver}12.8\,{\scriptsize$\pm$\,4.8} & 65.0\,{\scriptsize$\pm$\,5.1} & 23.3\,{\scriptsize$\pm$\,0.2} & 54.9\,{\scriptsize$\pm$\,7.6} & \cellcolor{silver}16.0\,{\scriptsize$\pm$\,5.7} \\
E2VID + RACE-6D, without CP & ours & all & -- & 33.5$^{1}$ & 56.9\,{\scriptsize$\pm$\,9.3} & 12.4\,{\scriptsize$\pm$\,1.7} & 56.0\,{\scriptsize$\pm$\,2.0} & 3.0\,{\scriptsize$\pm$\,1.7} & 48.5\,{\scriptsize$\pm$\,4.1} & 4.8\,{\scriptsize$\pm$\,4.8} & 24.6\,{\scriptsize$\pm$\,4.3} & 10.3\,{\scriptsize$\pm$\,2.3} \\
 &  & detected &  &  & 57.6\,{\scriptsize$\pm$\,9.3} & 12.5\,{\scriptsize$\pm$\,1.6} & 56.9\,{\scriptsize$\pm$\,2.6} & 3.1\,{\scriptsize$\pm$\,1.8} & 63.7\,{\scriptsize$\pm$\,3.0} & 5.1\,{\scriptsize$\pm$\,5.1} & 47.7\,{\scriptsize$\pm$\,6.2} & 15.4\,{\scriptsize$\pm$\,2.7} \\
E2VID + RACE-6D, with CP & ours & all & -- & \cellcolor{silver}52.4\,{\scriptsize$\pm$\,0.8} & 65.2\,{\scriptsize$\pm$\,6.7} & 11.0\,{\scriptsize$\pm$\,4.8} & 66.0\,{\scriptsize$\pm$\,6.4} & 27.1\,{\scriptsize$\pm$\,2.4} & 55.6\,{\scriptsize$\pm$\,4.0} & 21.7\,{\scriptsize$\pm$\,0.6} & 27.0\,{\scriptsize$\pm$\,4.0} & 4.6\,{\scriptsize$\pm$\,4.0} \\
 &  & detected &  &  & 65.6\,{\scriptsize$\pm$\,6.5} & 11.1\,{\scriptsize$\pm$\,4.7} & \cellcolor{silver}66.3\,{\scriptsize$\pm$\,6.7} & \cellcolor{gold}\textbf{27.2}\,{\scriptsize$\pm$\,2.5} & \cellcolor{silver}67.6\,{\scriptsize$\pm$\,1.1} & \cellcolor{silver}24.6\,{\scriptsize$\pm$\,0.3} & 45.2\,{\scriptsize$\pm$\,1.9} & 5.8\,{\scriptsize$\pm$\,4.5} \\
\bottomrule
\end{tabular}

\end{table*}

\subsection{Main results}
\label{sec:main}

Table~\ref{tab:main} holds the main result. With \cp{}, EvRACE-6D reaches between 37.8\,\% and 71.3\,\% \add{}$0.5d$ on the main protocols of the four physical benchmarks. On simulated EventHO3D it reaches 31.8\,\%, and on the synthetic test 69.0\,\%. Compared with the same weights without \cp{}, this is a gain of 13.7 points on YCB-Ev, 5.2 on Event6D, 18.0 on YCB-Ev SD real, 3.1 on E-POSE and 10.9 on EventHO3D. Compared with our baseline E2VID + RACE-6D, also with \cp{}, it is 11.7 points higher on YCB-Ev and 9.7 points on Event6D, on par on YCB-Ev SD real, and lower on E-POSE and EventHO3D (Sec.~\ref{sec:routes}). Compared with YOLO-6D-Pose (events), the published network for the same 21 objects, and with our additional training data, it scores 54.2\,\% against 15.2\,\% on the real recordings of YCB-Ev SD (Table~\ref{tab:published}). Figure~\ref{fig:qualitative} shows selected examples, and Appendix~\ref{app:examples}, Fig.~\ref{fig:fixed} shows windows we did not select.

At $0.1d$, EvRACE-6D reaches 6.1\,\% on YCB-Ev, 16.4\,\% on Event6D, 10.9\,\% on YCB-Ev SD real and 7.3\,\% on E-POSE main, against 38.6\,\% on synthetic test data. Part of the gap has to do with the labels. In YCB-Ev and YCB-Ev SD real, the labels are shifted against the events by a median of about 11 pixels, vertically in YCB-Ev and horizontally in YCB-Ev SD real. We estimated this on the small part of the labels with clear event edges. A prediction that fits the events exactly would reach 100\,\% at $0.5d$ but only 79.9\,\% and 89.7\,\% at $0.1d$. The shift thus explains part of the gap, but not most of it. \cp{} raises \add{}$0.1d$ on every benchmark with an enlarged canvas, on YCB-Ev and YCB-Ev SD real by more than a factor of two.

\paragraph{Published networks.} Table~\ref{tab:published} puts our results next to published numbers. On the synthetic test set of YCB-Ev SD, YOLO-6D-Pose (events) reports 29.8\,\% and 37.9\,\% for its two sizes~\cite{rojtberg2025ycbevsd}. EvRACE-6D trained on the same data alone reaches 69.0\,\% with the same scoring. On the real recordings, YOLO-6D-Pose reports 15.2\,\%, and our final network reaches 54.2\,\% with \cp{}. Our training data matter here: trained on YCB-Ev SD alone and without \cp{}, EvRACE-6D scores 0.0\,\% on these recordings.

On E-POSE, AEE~\cite{abdulhay2026aee} reports higher accuracy at $0.1d$ for the rotation alone on all four objects that both evaluations share, and for the full pose on three of them. This accuracy has a price. AEE trains one network per object, each on 40,000 templates of that object, and applies it to the crop of a separate detector. Networks, training and crops thus grow with the number of objects. EvRACE-6D detects all 21 objects and estimates their poses with one network in one pass. The rates of AEE count detected frames only, so we show ours for all targets and for detected ones. We follow AEE in using closest points for every object and its 12 of 18 recording conditions. \cp{} lowers the full-pose accuracy of EvRACE-6D on the bleach cleanser, from 18.2\,\% to 10.0\,\% of all targets, and raises it on the other three objects. On the wood block, EvRACE-6D is above AEE in every run, with 12.7\,\% of all targets against 2.5\,\%, and our baseline E2VID + RACE-6D with \cp{} reaches 27.1\,\%.

\subsection{Effect of \cp{}}
\label{sec:cpeffect}

\begin{table}[t]
\centering
\scriptsize
\setlength{\tabcolsep}{1.4pt}
\caption{\textbf{\cp{} improves both networks on every benchmark that needs a larger canvas.} \add{}$0.5d$ in percent for the same weights without and with \cp{}, and the gain in points. The baseline is E2VID + RACE-6D. Last column: the network that is ahead when both use \cp{}, and by how many points. \emph{On par} follows the rule of Sec.~\ref{sec:routesetup}. Means over three seeds or two chains, differences taken before rounding. Intervals and single chains: Appendix~\ref{app:gains}, Table~\ref{tab:gaindetails}.}
\label{tab:gains}
\begin{tabular}{@{}lrrr@{\hspace{6pt}}rrr@{\hspace{6pt}}l@{}}
\toprule
 & \multicolumn{3}{c}{\textbf{EvRACE-6D (ours)}} & \multicolumn{3}{c}{Baseline} & Ahead when \\
\cmidrule(r){2-4}\cmidrule(r){5-7}
Benchmark & without & with CP & gain & without & with CP & gain & both use CP \\
\midrule
YCB-Ev & 24.1 & 37.8 & \textbf{$+$13.7} & 15.6 & 26.1 & \textbf{$+$10.5} & \textbf{ours, by 11.7} \\
Event6D & 66.1 & 71.3 & \textbf{$+$5.2} & 53.6 & 61.6 & \textbf{$+$8.0} & \textbf{ours, by 9.7} \\
EventHO3D & 20.9 & 31.8 & \textbf{$+$10.9} & 30.5 & 48.5 & \textbf{$+$18.0} & baseline, by 16.6 \\
YCB-Ev SD real & 42.3 & 60.3 & \textbf{$+$18.0} & 35.4 & 60.8 & \textbf{$+$25.4} & on par ($-0.5$) \\
E-POSE main & 44.6 & 47.7 & \textbf{$+$3.1} & 40.2 & 61.8 & \textbf{$+$21.6} & baseline, by 14.1 \\
E-POSE release & 29.1 & 32.5 & \textbf{$+$3.4} & 25.0 & 43.2 & \textbf{$+$18.3} & baseline, by 10.7 \\
\bottomrule
\end{tabular}

\end{table}

Table~\ref{tab:gains} answers two questions: what \cp{} adds to a trained network, and which network is ahead when both use it. \cp{} raises the accuracy at $0.5d$ in every run, on every benchmark with an enlarged canvas and for both routes. The direct route gains between 3.1 points on E-POSE main and 18.0 points on YCB-Ev SD real. The two chains of the reconstruction route gain between 7.4 and 29.8 points (Appendix~\ref{app:gains}, Table~\ref{tab:gaindetails}). With \cp{} on both sides, EvRACE-6D is ahead on YCB-Ev and Event6D, and the reconstruction route on EventHO3D and E-POSE (Sec.~\ref{sec:routes}).

Table~\ref{tab:errors} shows where the gain comes from. On YCB-Ev SD real, recall rises from 81.7\,\% to 94.0\,\%, and the median depth error on targets detected with both decoders falls from 74.9 to 40.3\,mm. For the direct route, rotation improves on YCB-Ev, from 78 to 63 degrees, and changes little elsewhere. On E-POSE main the direct route gains by finding more objects, while its rotation and depth errors stay almost the same.

\begin{table}[t]
\centering
\scriptsize
\setlength{\tabcolsep}{1.7pt}
\caption{What does the canvas change, and which correction fits which case? \textbf{(a)}~The same events on a larger, zero-padded canvas (200 synthetic windows, 3,699 targets, three seeds). Both valid ratios and \cp{} recover most of the loss. \textbf{(b)}~A larger sensor image fills the canvas, as in our benchmarks (YCB-Ev SD real, three seeds). Only \cp{} helps here. \add{} in percent, box overlap (IoU) and depth error in mm, means over seeds. \swatch{gold}{\textbf{Gold}}: best corrected value of a column, with the number in bold if it is ours. \swatch{silver}{Silver}: second best.}
\label{tab:canvas}
\begin{tabular}{@{}lrrrrr@{}}
\toprule
 & \multicolumn{4}{c}{(a) Padded canvas, synthetic} & (b) Filled \\
\cmidrule(r){2-5}\cmidrule{6-6}
Decoder & $0.5d$\,$\uparrow$ & $0.1d$\,$\uparrow$ & IoU\,$\uparrow$ & Depth\,$\downarrow$ & $0.5d$\,$\uparrow$ \\
\midrule
No padding, $640\times480$ & 67.55\,{\scriptsize$\pm$\,0.38} & 38.26\,{\scriptsize$\pm$\,0.50} & 0.893 & 21.8 & -- \\
\midrule
Without CP & 48.68\,{\scriptsize$\pm$\,2.62} & 2.46\,{\scriptsize$\pm$\,0.87} & 0.328 & 77.3 & 42.28\,{\scriptsize$\pm$\,3.80} \\
Padding masked in decoder & 47.96\,{\scriptsize$\pm$\,2.81} & 2.94\,{\scriptsize$\pm$\,1.28} & 0.327 & 77.2 & -- \\
CP, returned boxes only & 48.66\,{\scriptsize$\pm$\,2.55} & 2.38\,{\scriptsize$\pm$\,0.84} & 0.516 & 77.3 & -- \\
CP, first boxes only & 64.35\,{\scriptsize$\pm$\,0.11} & 25.73\,{\scriptsize$\pm$\,0.57} & 0.817 & 32.8 & -- \\
CP, sampling only & 64.51\,{\scriptsize$\pm$\,0.29} & 27.27\,{\scriptsize$\pm$\,0.51} & 0.292 & \cellcolor{silver}29.0 & -- \\
Valid ratios and mask & \cellcolor{gold}65.29\,{\scriptsize$\pm$\,0.44} & \cellcolor{gold}31.81\,{\scriptsize$\pm$\,0.30} & \cellcolor{gold}0.863 & \cellcolor{gold}27.2 & \cellcolor{silver}43.25\,{\scriptsize$\pm$\,3.83} \\
\textbf{CP (ours)} & \cellcolor{silver}64.55\,{\scriptsize$\pm$\,0.36} & \cellcolor{silver}29.28\,{\scriptsize$\pm$\,0.33} & \cellcolor{silver}0.830 & \cellcolor{silver}29.0 & \cellcolor{gold}\textbf{60.29}\,{\scriptsize$\pm$\,1.56} \\
\bottomrule
\end{tabular}

\end{table}

\begin{figure*}[t]
\centering
\includegraphics[width=\textwidth]{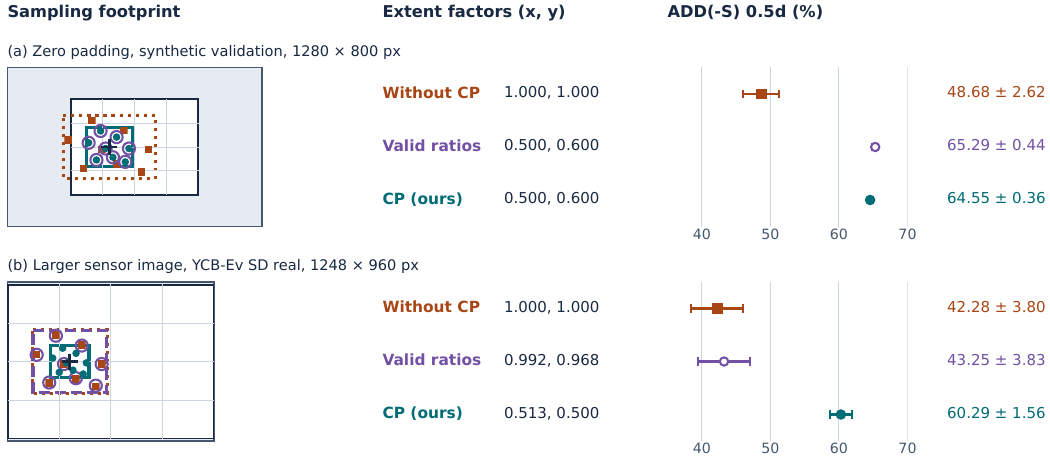}
\caption{\cp{} and valid ratios. \textbf{(a)}~With zero padding, both use the same factor for the extents and recover most of the loss. \textbf{(b)}~When a larger sensor image fills the canvas, valid ratios are close to one and leave the result nearly unchanged. Points show the mean over three seeds, bars the standard deviation.}
\label{fig:mechanism}
\end{figure*}

\paragraph{Controlled canvas test.} To isolate the canvas, we place $640\times480$ validation windows of YCB-Ev SD on a canvas of $1280\times800$ pixels and fill the rest with zeros. The events and the viewing rays of the object pixels do not change. The legacy decoder drops from 67.5\,\% to 48.7\,\% at $0.5d$ and from 38.3\,\% to 2.5\,\% at $0.1d$ (Table~\ref{tab:canvas}a). \cp{} recovers 84\,\% of the loss at $0.5d$. Correcting only the returned boxes leaves the pose accuracy where it was. Correcting only the sampling recovers most of it. So does correcting only the first reference boxes, which determine where the decoder starts to sample. The loss thus arises where features are sampled. On the full validation part of \dsname{}, the same padding costs 16.1 points, and \cp{} recovers 13.5 of them.

\paragraph{Relation to valid ratios.} On padded images, valid ratios with a mask over the padding do slightly better than \cp{}: 65.3\,\% against 64.5\,\% in Table~\ref{tab:canvas}, and better in all four padding layouts we tested, for all three seeds and both thresholds. They also shift the coordinates used in box refinement, which \cp{} does not. A larger sensor image that fills the canvas is the case that occurs in our benchmarks, and the one \cp{} is made for (Table~\ref{tab:canvas}b, Fig.~\ref{fig:mechanism}). On YCB-Ev SD real, valid ratios gain $1.0\pm0.2$ points over the legacy decoder, and \cp{} gains 17.0 points more.

\paragraph{Other networks.} \cp{} is made for decoders that scale their sampling by box extents. PoET~\cite{jantos2023poet}, an RGB pose transformer, embeds box coordinates in its queries instead, and there \cp{} helps only in part. On YCB-V images with ground-truth boxes, padding reduces PoET from 94.6\,\% to below 1\,\% at $0.5d$. Expressing the query boxes in the original units recovers 47\,\% (centred image) and 45\,\% (image at the top left) of the loss, less than the half we had set as the criterion for success. With its own padding mask, PoET reaches 90.2\,\% for the top-left layout. The convolutional YOLO-6D-Pose (RGB)~\cite{maji2024yolo6d}, which works in pixels, changes by at most 1.2 points under the same padding. The problem therefore depends on how a decoder uses normalised boxes, and so does the remedy.

\paragraph{Run time.} On an RTX~4090 with batch size one and a canvas of $1280\times800$, the median time from events in GPU memory to poses rises from 21.4 to 21.8\,ms with \cp{}.

\subsection{Events or reconstructed images}
\label{sec:routes}

The two routes in Table~\ref{tab:main} differ in their input and share architecture, training data and schedule. With \cp{} on both sides (last column of Table~\ref{tab:gains}), the direct route is better at $0.5d$ on YCB-Ev by 11.7 points and on Event6D by 9.7 points. On YCB-Ev SD real the difference is 0.5 points and the routes are on par. The reconstruction route is better on E-POSE, by 14.1 points on the main and 10.7 points on the release protocol, and on the simulated EventHO3D by 16.6 points. With the legacy decoder, the direct route was ahead on E-POSE by 4.3 points. The correction of the decoder thus changed the conclusion of this comparison, which is a reason to report both.

On E-POSE main, fewer missed objects account for 6.4 of the 14.1 points, and fewer wrong poses of detected objects for the other 7.7. The recurrent state of E2VID matters here. If we reset it before each evaluated window, the reconstruction route with \cp{} drops from 61.8\,\% to 28.4\,\%, and all 43 sequences lose accuracy. The reset also makes the images differ from the training images, so the experiment does not separate the value of history from the value of the image representation.

The direct route is faster. From events in main memory to poses, it takes 22.8\,ms per window, and the reconstruction route 35.4\,ms (without \cp{}, $640\times480$).

\subsection{What the synthetic video contributes}
\label{sec:transfer}

\begin{table*}[t]
\centering
\footnotesize
\setlength{\tabcolsep}{7pt}
\caption{Effect of the training data, \add{}$0.5d$ in percent, without \cp{}. Rows add one ingredient at a time. Mean $\pm$ standard deviation over three seeds. $^1$~One run. E-POSE is the main protocol. \swatch{gold}{\textbf{Gold}}: highest mean of a column. \swatch{silver}{Silver}: second highest. $\uparrow$: higher is better.}
\label{tab:transfer}
\begin{tabular}{@{}lrrrrrr@{}}
\toprule
Training data & Synthetic\,$\uparrow$ & YCB-Ev\,$\uparrow$ & Event6D\,$\uparrow$ & EventHO3D\,$\uparrow$ & YCB-Ev SD real\,$\uparrow$ & E-POSE\,$\uparrow$ \\
\midrule
YCB-Ev SD only & \cellcolor{gold}\textbf{72.3}\,{\scriptsize$\pm$\,0.1} & 2.1$^{1}$ & 9.7$^{1}$ & 0.0\,{\scriptsize$\pm$\,0.0} & 0.0$^{1}$ & 0.0\,{\scriptsize$\pm$\,0.0} \\
+ \dsname{} (ours) & \cellcolor{silver}69.6\,{\scriptsize$\pm$\,0.1} & 20.0\,{\scriptsize$\pm$\,1.3} & 61.8\,{\scriptsize$\pm$\,3.8} & 16.4\,{\scriptsize$\pm$\,1.2} & 30.2\,{\scriptsize$\pm$\,4.4} & 34.4\,{\scriptsize$\pm$\,2.4} \\
+ clip fine-tuning & 68.8\,{\scriptsize$\pm$\,0.0} & \cellcolor{silver}22.1\,{\scriptsize$\pm$\,1.3} & \cellcolor{silver}65.1\,{\scriptsize$\pm$\,1.3} & \cellcolor{silver}19.4\,{\scriptsize$\pm$\,0.9} & \cellcolor{silver}35.5\,{\scriptsize$\pm$\,4.0} & \cellcolor{silver}38.5\,{\scriptsize$\pm$\,2.3} \\
+ independent viewpoints (ours, final) & 69.0\,{\scriptsize$\pm$\,0.2} & \cellcolor{gold}\textbf{24.1}\,{\scriptsize$\pm$\,1.9} & \cellcolor{gold}\textbf{66.1}\,{\scriptsize$\pm$\,0.7} & \cellcolor{gold}\textbf{20.9}\,{\scriptsize$\pm$\,2.6} & \cellcolor{gold}\textbf{42.3}\,{\scriptsize$\pm$\,3.8} & \cellcolor{gold}\textbf{44.6}\,{\scriptsize$\pm$\,0.6} \\
\midrule
E2VID + RGB RACE-6D, no adaptation & -- & 1.6$^{1}$ & 5.5$^{1}$ & 11.9$^{1}$ & 13.7$^{1}$ & 4.0$^{1}$ \\
\bottomrule
\end{tabular}

\end{table*}

Trained on YCB-Ev SD alone,\footnote{The networks of this section are evaluated without \cp{}. Results with \cp{} will follow in an update of this paper.} EvRACE-6D reaches 72.3\,\% on the matching synthetic test set but at most 9.7\,\% on real recordings (Table~\ref{tab:transfer}). Replacing half of the training windows by \dsname{} costs 2.7 points on the synthetic test and raises the physical benchmarks to between 20.0\,\% and 61.8\,\%. Fine-tuning on clips and the viewpoint windows add further gains. In three matched pairs of runs, the viewpoint windows alone add 10.2 points on YCB-Ev SD real (95\,\% sequence interval 6.9 to 13.6), 5.1 on E-POSE main, 3.2 on EventHO3D and 3.2 on YCB-Ev. The gain of 1.5 points on Event6D is not reliable.

The last row of Table~\ref{tab:transfer} applies the published RGB weights of RACE-6D to E2VID images without any adaptation. It stays below 14\,\% everywhere, so training on synthetic events or on their reconstructions is needed. On the RGB frames of YCB-Ev, the same RGB network reaches 51.3\,\% at $0.5d$ and 6.0\,\% at $0.1d$. The frames come from another camera with its own labels, so this is a reference point and not a paired comparison.

\begin{table}[t]
\centering
\scriptsize
\setlength{\tabcolsep}{2.2pt}
\caption{Motion and viewpoint coverage. Each network is trained on 2,500 windows from 100 generated scenes only. \add{}$0.5d$ in percent, without \cp{}, two seeds. \emph{Spread} is the mean angle between the views of an object in the training data. \swatch{gold}{\textbf{Gold}}: highest mean of a column. \swatch{silver}{Silver}: second highest.}
\label{tab:motion}
\begin{tabular}{@{}llrrrr@{}}
\toprule
Motion & Views & Spread & YCB-Ev\,$\uparrow$ & Event6D\,$\uparrow$ & EventHO3D\,$\uparrow$ \\
\midrule
Linear motion & Independent & 57.8$^\circ$ & \cellcolor{gold}\textbf{18.9}\,{\scriptsize$\pm$\,0.2} & \cellcolor{gold}\textbf{60.9}\,{\scriptsize$\pm$\,3.0} & \cellcolor{gold}\textbf{17.9}\,{\scriptsize$\pm$\,1.2} \\
Linear and rotation & Along trajectory & 14.9$^\circ$ & 12.5\,{\scriptsize$\pm$\,0.3} & 45.9\,{\scriptsize$\pm$\,4.1} & 7.4\,{\scriptsize$\pm$\,0.0} \\
Full mixture & Along trajectory & 11.0$^\circ$ & 11.0\,{\scriptsize$\pm$\,1.3} & \cellcolor{silver}48.6\,{\scriptsize$\pm$\,4.3} & \cellcolor{silver}7.5\,{\scriptsize$\pm$\,1.5} \\
Linear motion & As full mixture & 10.2$^\circ$ & \cellcolor{silver}12.7\,{\scriptsize$\pm$\,0.1} & 37.1\,{\scriptsize$\pm$\,0.3} & 1.3\,{\scriptsize$\pm$\,0.6} \\
\bottomrule
\end{tabular}

\end{table}

\paragraph{Motion or viewpoints?} Table~\ref{tab:motion} separates two properties of the generated data. Each network sees 100 scenes and 2,500 windows, starts from the RGB weights and is trained for 72 epochs. In the first row, every window has its own viewpoint and linear motion as in YCB-Ev SD. In the next two, the windows come from continuous trajectories, first with rotation and then with the full mixture of motions. These trajectories cover a much smaller range of views, and accuracy drops by 6.4 to 15.0 points. The last row removes this difference: it uses linear motion at the viewpoints of the full mixture. Against this control, the full mixture gains 11.6 points on Event6D and 6.2 points on EventHO3D, and it is on par on YCB-Ev. Viewpoint coverage thus has the largest effect, and varied motion helps on the two benchmarks with hand-held objects once viewpoints are equal.

Two details belong to this result. We had required beforehand that the last two rows agree in view spread within 0.5 degrees. They differ by 0.8 degrees, because the full mixture contains independently moving objects that the control leaves out. The 26,622 object instances that both sets share have the same poses within 0.001\,mm. Also, the first row nearly matches the network trained on \dsname{} and YCB-Ev SD (Table~\ref{tab:transfer}, second row) with far fewer distinct windows. Our generator thus helps through more than motion: much of the step from YCB-Ev SD to our data comes from its new scenes, rendering and sensor settings, which these runs do not separate.

\section{Limitations}
\label{sec:limits}

\paragraph{Accuracy.} Results at $0.1d$ on real data stay between 4\,\% and 17\,\% with \cp{}. Rotation errors are large on YCB-Ev, E-POSE and EventHO3D with either decoder, and most wrong poses on E-POSE have a depth error above half the object diameter. Applications that need precise poses require refinement.

\paragraph{Use of test results.} \cp{} has no tuned parameter and was developed on synthetic data, after the evaluation of the unchanged decoder. The decision to leave a temporal memory out of the final network was also informed by real test results: validation on synthetic data favoured the memory, and two real benchmarks did not (Appendix~\ref{app:temporal}). Finally, three ranges of the generator, for linear speed, rotation speed and the readout limit, were set after a look at pose and event-rate statistics of YCB-Ev, Event6D and YCB-Ev SD real. No events or labels of these datasets entered the training.

\paragraph{Labels.} The labels of YCB-Ev and YCB-Ev SD real are shifted against the events, and we do not correct this. The label timing of 47 of the 90 E-POSE recordings could not be verified. They appear only in the release protocol. YCB-Ev SD, which provides half of the training windows of stage~1, contains unlabelled copies of target objects (Appendix~\ref{app:copies}). Training treats them as background, and we have not measured what this costs on real data.

\paragraph{Coverage.} All objects are known in training and belong to YCB-V. Only YCB-Ev and YCB-Ev SD real show several labelled objects per window. The main protocol of E-POSE has low light for one object only. EventHO3D has simulated events and supports no claim about time scales below its 33\,ms frame interval. We have no frame-based baseline on E-POSE, because its public release contains no images that we could use. We therefore cannot show a condition in which frames fail and events do not. Our generator does not model hands, although two benchmarks show hand-held objects. Rendering hands and grasps is a direct next step for future work.

\paragraph{Canonical pixels.} \cp{} assumes that inputs are mapped to the training focal length. It leaves the encoder unmasked and does not recover the whole loss under padding, where valid ratios do slightly better. We compared it with valid ratios on one physical benchmark, and it did not transfer to PoET.

\section{Conclusion}
\label{sec:conclusion}

EvRACE-6D estimates the 6D poses of many objects from one short event window with set prediction, to our knowledge for the first time. Trained on synthetic events from an RGB initialisation, it transfers to all four physical benchmarks we tested and reaches up to 71.3\,\% \add{}$0.5d$. The largest step in transfer came from adding \dsname{} to the training. Within our generated data, viewpoint coverage had the largest effect we could isolate, and varied motion helped on two of three benchmarks at equal coverage. \cp{} expresses box extents in training pixels and improved every benchmark that needs a larger canvas, by up to 18.0 points for EvRACE-6D, and it improved reconstructed images as well, all without retraining. We also tested DINOv3~\cite{simeoni2025dinov3} as a teacher during training (Appendix~\ref{app:dinov3}): without \cp{} it adds 7.1 points on YCB-Ev SD real, and with \cp{} it brings no overall gain. Reconstructed images remain a strong alternative and are better on E-POSE. Finer accuracy, rotation in particular, is the next goal, and with one network for 21 objects and 22.8\,ms per window EvRACE-6D is a fast starting point for it.

Code and dataset will be released upon acceptance.

\bibliographystyle{abbrvnat}
\bibliography{references}

\clearpage
\appendix
\suppressfloats[t]
\renewcommand{\dbltopfraction}{0.95}
\section{Tested variants}
\label{app:variants}

We tested several extensions, some before and some after we fixed the final network. None improved the results on real data consistently, so none is part of it. Table~\ref{tab:modules} lists the changes, all without \cp{} unless noted otherwise. We read them by the rule of Sec.~\ref{sec:routesetup}.

\begin{table}[t]
\centering
\scriptsize
\setlength{\tabcolsep}{2pt}
\caption{Change of \add{}$0.5d$ in points when a module is added, mean over three paired runs, without \cp{}. Bold and coloured: all pairs agree in sign and the mean change is at least 2 points, \swatch{gain}{green} for a gain and \swatch{loss}{orange} for a loss. HO3D is EventHO3D, Synth.\ the synthetic test, and E-POSE the main protocol. Upper part: against matched controls of an earlier recipe without viewpoint windows. Lower part: against the final network.}
\label{tab:modules}
\begin{tabular}{@{}lrrrrrr@{}}
\toprule
Module & YCB-Ev\,$\uparrow$ & Event6D\,$\uparrow$ & HO3D\,$\uparrow$ & \shortstack[r]{YCB-Ev\\SD real}\,$\uparrow$ & E-POSE\,$\uparrow$ & Synth.\,$\uparrow$ \\
\midrule
Twist head & $+0.3$ & $-0.1$ & $+0.4$ & $-2.5$ & $+1.9$ & $-0.1$ \\
Query memory & \cellcolor{loss}\textbf{$-$3.7} & $-3.4$ & $+2.8$ & \cellcolor{loss}\textbf{$-$7.1} & \cellcolor{gain}\textbf{$+$7.0} & $-0.2$ \\
Contrast loss & $-0.5$ & $+1.1$ & $-1.1$ & $-2.5$ & $-0.2$ & $-0.1$ \\
\midrule
Scene memory & $+1.4$ & \cellcolor{loss}\textbf{$-$3.1} & $-0.5$ & $+0.1$ & \cellcolor{loss}\textbf{$-$4.2} & $-0.5$ \\
Long time surface & \cellcolor{gain}\textbf{$+$3.0} & $-3.1$ & $+0.2$ & $+1.3$ & $-9.2$ & $-0.4$ \\
Dense depth loss & $-0.3$ & \cellcolor{loss}\textbf{$-$2.4} & $+1.9$ & $-0.9$ & $+0.2$ & $-0.6$ \\
DINOv3 alignment & \cellcolor{gain}\textbf{$+$2.3} & $-2.9$ & $+2.0$ & \cellcolor{gain}\textbf{$+$7.1} & $+2.0$ & \cellcolor{loss}\textbf{$-$2.3} \\
\bottomrule
\end{tabular}

\end{table}

\subsection{Temporal modules}
\label{app:temporal}

\paragraph{Velocity head and query memory.} A \emph{twist head} predicts the linear and angular velocity of each object. It changes pose accuracy on no benchmark reliably. On synthetic data its rotation rate is hardly better than predicting zero. The \emph{query memory} moves the object queries of the previous window along the predicted velocity and passes them to the next window. Against a control with the same number of training epochs, it gains 2.2 points on synthetic clips and 7.0 on E-POSE main, but loses 3.7 on YCB-Ev and 7.1 on YCB-Ev SD real.

\paragraph{Contrast maximisation.} An auxiliary loss rewards velocities that align the events of an object~\cite{gallego2018cmax}. It changes no benchmark reliably.

\paragraph{Feature memory.} In the style of EvRT-DETR~\cite{torbunov2025evrtdetr}, we froze the network after stage~1 and trained a convolutional LSTM~\cite{shi2015convlstm} on its multi-scale features (two seeds). It changes YCB-Ev by $-1.3$, YCB-Ev SD real by $-5.0$, EventHO3D by $+0.3$ and Event6D by $-1.3$ points.

\paragraph{Scene memory and long time surface.} A learned \emph{scene memory} of earlier windows loses 3.1 points on Event6D and 4.2 on E-POSE main against the final network. Compared with a control that has the same additional heads and no memory, it gains 11.5 points on Event6D. A fixed time surface over a longer history, without a learned memory, gains 11.6 points over the same control. The benefit thus comes from the longer history, and it does not exceed the accuracy lost through the additional heads. One of the three runs with the long time surface collapses on E-POSE, which explains the large mean change there.

\begin{figure*}[t]
\centering
\includegraphics[width=\textwidth]{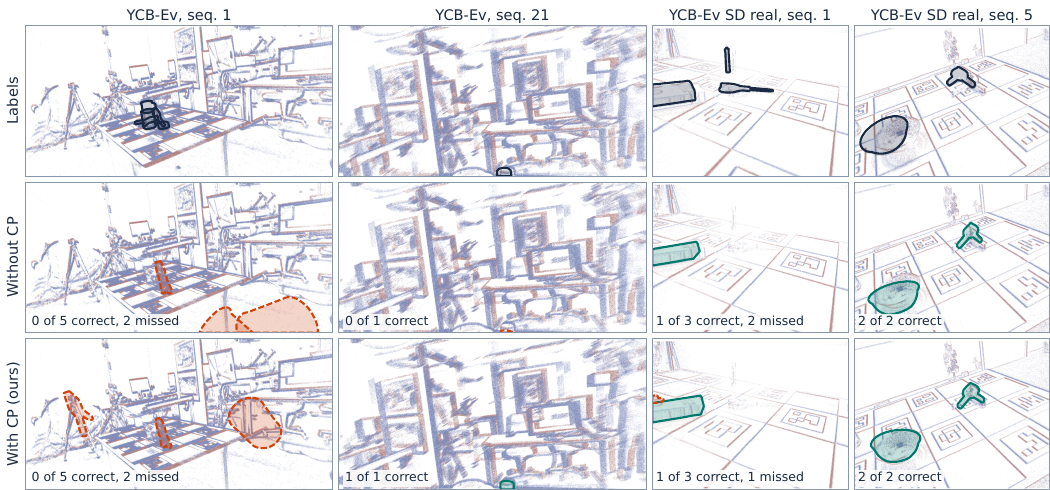}
\caption{Windows fixed before we looked at them: the middle evaluated window of the first and the last sequence of YCB-Ev and of YCB-Ev SD real. Drawing as in Fig.~\ref{fig:qualitative}. YCB-Ev sequence~1 is a complete failure with both decoders.}
\label{fig:fixed}
\end{figure*}

\subsection{Adaptation to unlabelled recordings}
We fine-tuned an earlier network on unlabelled YCB-Ev sequences in a mean-teacher scheme, in which a running average of the network provides the training labels. These sequences were kept apart from the test sequences. Against a control without this data (two pairs), \add{}$0.5d$ falls by 12.6 points on the remaining YCB-Ev sequences, 24.4 on Event6D, 5.0 on EventHO3D and 13.1 on YCB-Ev SD real. We did not tune the method further on test data.

\subsection{Alignment with DINOv3 features}
\label{app:dinov3}

\begin{table}[t]
\centering
\scriptsize
\setlength{\tabcolsep}{3pt}
\caption{Alignment with DINOv3 features in training, \add{}$0.5d$ in percent, mean $\pm$ standard deviation over three seeds. \swatch{gain}{Green} and \swatch{loss}{orange}: better or worse than the final network with the same decoder, by the rule of Sec.~\ref{sec:routesetup}.}
\label{tab:dinov3}
\begin{tabular}{@{}lrrrr@{}}
\toprule
 & \multicolumn{2}{c}{without CP} & \multicolumn{2}{c}{with CP (ours)} \\
\cmidrule(r){2-3}\cmidrule{4-5}
Benchmark & Final\,$\uparrow$ & + DINOv3\,$\uparrow$ & Final\,$\uparrow$ & + DINOv3\,$\uparrow$ \\
\midrule
Synthetic & 69.00\,{\scriptsize$\pm$\,0.18} & \cellcolor{loss}66.67\,{\scriptsize$\pm$\,0.12} & 69.00\,{\scriptsize$\pm$\,0.18} & \cellcolor{loss}66.67\,{\scriptsize$\pm$\,0.12} \\
YCB-Ev & 24.05\,{\scriptsize$\pm$\,1.93} & \cellcolor{gain}26.39\,{\scriptsize$\pm$\,0.36} & 37.77\,{\scriptsize$\pm$\,1.06} & \cellcolor{loss}33.11\,{\scriptsize$\pm$\,0.96} \\
Event6D & 66.13\,{\scriptsize$\pm$\,0.71} & 63.21\,{\scriptsize$\pm$\,2.15} & 71.34\,{\scriptsize$\pm$\,1.22} & \cellcolor{loss}66.89\,{\scriptsize$\pm$\,0.77} \\
EventHO3D & 20.90\,{\scriptsize$\pm$\,2.57} & 22.90\,{\scriptsize$\pm$\,1.58} & 31.82\,{\scriptsize$\pm$\,1.89} & 31.52\,{\scriptsize$\pm$\,0.39} \\
YCB-Ev SD real & 42.28\,{\scriptsize$\pm$\,3.80} & \cellcolor{gain}49.40\,{\scriptsize$\pm$\,1.33} & 60.29\,{\scriptsize$\pm$\,1.56} & 58.50\,{\scriptsize$\pm$\,1.93} \\
E-POSE main & 44.57\,{\scriptsize$\pm$\,0.65} & 46.57\,{\scriptsize$\pm$\,3.39} & 47.70\,{\scriptsize$\pm$\,1.74} & 49.91\,{\scriptsize$\pm$\,1.31} \\
E-POSE release & 29.12\,{\scriptsize$\pm$\,0.99} & 31.42\,{\scriptsize$\pm$\,2.58} & 32.52\,{\scriptsize$\pm$\,0.91} & \cellcolor{gain}35.09\,{\scriptsize$\pm$\,1.08} \\
\bottomrule
\end{tabular}

\end{table}

Recent work distils image foundation models into event encoders~\cite{cao2026gep,chen2026scaleevent,wang2026hyperred,bartolomei2025depthanyevent}. We add a loss that aligns encoder features at stride 16 with DINOv3~\cite{simeoni2025dinov3} features of the rendered RGB image. The teacher is not needed at inference. Table~\ref{tab:dinov3} shows the results. Without \cp{}, alignment gains 7.1 points on YCB-Ev SD real and 2.3 on YCB-Ev, where the sequence interval includes zero. It loses 2.3 points on the synthetic test and is on par on the other main protocols. With \cp{}, the picture changes: alignment is worse on YCB-Ev ($-4.7$), Event6D ($-4.4$) and the synthetic test ($-2.3$), on par on YCB-Ev SD real, EventHO3D and E-POSE main, and better on E-POSE release only ($+2.6$). It does not improve the network overall.

\subsection{Dense depth supervision}
An additional loss on dense depth was meant to reduce depth errors. It loses 2.4 points on Event6D and is on par elsewhere. The share of depth failures falls on one of five real or simulated benchmarks, where we had predicted three.

\section{Motion primitives of the generator}
\label{app:motions}

\begin{figure*}[t]
\centering
\includegraphics[width=0.9\textwidth]{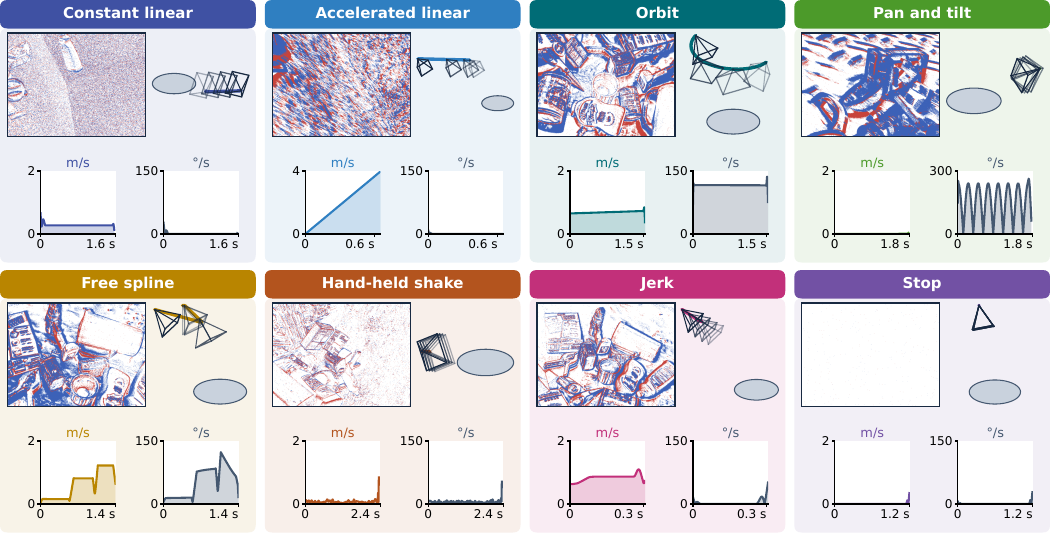}
\caption{The eight camera primitives, each cut from a generated sequence. Top left of each cell: events of 10\,ms (red and blue by polarity). Top right: path of the camera with four camera poses from light to dark, and the object pile as a grey disc. Bottom: linear and angular speed of the camera over the segment, taken from the curves behind the labels. Short steps at the ends are the transitions to the neighbouring segments. The examples come from test renderings, some with the slightly narrower speed limits of an earlier version.}
\label{fig:motions}
\end{figure*}

Figure~\ref{fig:motions} shows one rendered example of each of the eight camera primitives. A sequence chains two to six of them, so that fast and slow motion, rotation and rest follow each other under one simulated sensor. Independently moving objects draw on six of the same primitives with ranges of their own.

\section{Unlabelled copies in YCB-Ev SD}
\label{app:copies}

The scenes of YCB-Ev SD contain distractor objects without labels. In the images we inspected, many of them are YCB-V objects, and thus unlabelled copies of the target classes. To measure the extent, we rendered the labelled objects at their labelled poses and compared the result with the depth images of the dataset, on 500 random views per split. Unlabelled geometry hides 4.8\,\% of the pixels of labelled objects in the test set and 5.4\,\% in the training set.

This affects the synthetic test. Our evaluation pairs each labelled object with the highest-scoring prediction of its class. If the network detects an unlabelled copy with a higher score, the labelled object counts as a failure even if the pose of the copy is right. For the final network, 5.9\,\% of the labelled objects are paired with a prediction that fits a copy, and 96\,\% of these pairs fail. If we instead pair these objects with their best prediction that does not fit a copy, \add{}$0.5d$ rises from 69.0\,\% to $72.9\pm0.2$\,\% (mean and standard deviation over three seeds). Our test for copies misses some of them, for example thin objects. A looser criterion, which excludes every prediction on unlabelled geometry and thus also excuses some genuine errors, gives 75.0\,\%. The standard pairing therefore understates the accuracy of our network on this test set by about 4 to 6 points. All other tables and comparisons in this paper use the standard pairing.

The copies also affect training, since a query that finds one is taught to report background. We changed neither the data nor the training because of this, and we have not measured the effect on real recordings.

\section{Examples chosen without selection}
\label{app:examples}

Figure~\ref{fig:qualitative} shows cases that work well. Figure~\ref{fig:fixed} shows full windows chosen by position in the sequence, before we had seen them. They contain correct poses, missed objects and one complete failure. Over all windows and for the seed shown, EvRACE-6D with \cp{} gets every labelled object right in 6.1\,\% of the windows on YCB-Ev (up to 14 objects per window), 72.4\,\% on Event6D, 28.2\,\% on YCB-Ev SD real, 44.8\,\% on E-POSE main and 33.9\,\% on EventHO3D. Without \cp{}, the shares are 1.9\,\%, 66.8\,\%, 18.6\,\%, 37.4\,\% and 23.7\,\%.

\section{Gains through \texorpdfstring{\cp{}}{CP} in detail}
\label{app:gains}

Table~\ref{tab:gaindetails} adds the variation between runs and recordings to Table~\ref{tab:gains}. For EvRACE-6D, the sequence interval of the gain lies above zero on every benchmark. Both chains of our baseline gain on every benchmark as well.

\begin{table}[t]
\centering
\scriptsize
\setlength{\tabcolsep}{3pt}
\caption{Details of Table~\ref{tab:gains}, \add{}$0.5d$ in points. EvRACE-6D: gain through \cp{}, mean $\pm$ standard deviation over three paired seeds, and 95\,\% sequence interval. E2VID + RACE-6D: gain of each chain. Last column: EvRACE-6D minus this baseline, both with \cp{}, mean over all six pairs of runs.}
\label{tab:gaindetails}
\begin{tabular}{@{}lrrrrr@{}}
\toprule
 & \multicolumn{2}{c}{EvRACE-6D (ours)} & \multicolumn{2}{c}{E2VID + RACE-6D} & EvRACE-6D \\
\cmidrule(r){2-3}\cmidrule(r){4-5}
Benchmark & Gain & 95\% interval & Chain 1 & Chain 2 & $-$ baseline \\
\midrule
YCB-Ev & 13.72\,{\scriptsize$\pm$\,1.79} & [10.67, 16.32] & 9.49 & 11.49 & $+11.69$ \\
Event6D & 5.21\,{\scriptsize$\pm$\,0.53} & [3.93, 6.95] & 7.43 & 8.53 & $+9.73$ \\
EventHO3D & 10.92\,{\scriptsize$\pm$\,0.68} & [8.01, 14.18] & 18.79 & 17.12 & $-16.64$ \\
YCB-Ev SD real & 18.01\,{\scriptsize$\pm$\,4.90} & [6.07, 28.64] & 21.03 & 29.78 & $-0.54$ \\
E-POSE main & 3.12\,{\scriptsize$\pm$\,1.43} & [0.70, 5.64] & 19.21 & 23.91 & $-14.09$ \\
E-POSE release & 3.40\,{\scriptsize$\pm$\,0.23} & [1.92, 4.96] & 16.98 & 19.55 & $-10.71$ \\
\bottomrule
\end{tabular}

\end{table}

\end{document}